\pdfoutput=1
\documentclass[letterpaper]{article}
\usepackage[preprint]{aaai2027}
\usepackage[hyphens]{url}
\usepackage{graphicx}
\usepackage{natbib}
\usepackage{caption}
\usepackage{booktabs}
\usepackage{paralist}
\usepackage{tikz}
\usetikzlibrary{arrows.meta,positioning}
\usepackage{amsmath}
\usepackage{amssymb}
\usepackage{multirow}
\usepackage{array}
\usepackage{enumitem}
\definecolor{cGame}{HTML}{C0392B}
\definecolor{cSens}{HTML}{2E8B57}
\usepackage{algorithm}
\usepackage{algorithmic}
\usetikzlibrary{fit,backgrounds,calc}
\usepackage{pgfplots}
\pgfplotsset{compat=1.16}
\definecolor{cProc}{HTML}{3C6699}
\definecolor{cInk}{HTML}{2B3A4A}
\usepackage{capt-of}
\usepackage{placeins}
\copyrighttext{Accepted at the 41st AAAI Conference on Artificial Intelligence (AAAI-27). Author version with appendices.}
\newcommand{\cvm}{\text{CVM}}

\title{Accuracy Is Not Validity: Construct Validity Auditing for LLM Essay Graders}
\makeatletter
\providecommand{\corresponding}{}
\newcommand{\jointcorresponding}{%
  \ifdefined\aaai@corrmultitrue
    \global\aaai@corrmultitrue
  \fi}
\makeatother
\author{
    \jointcorresponding
    Yaoshuo Wu\textsuperscript{\rm 1},
    Haiqin Yang\textsuperscript{\rm 1,2,3}\corresponding,
    Zhong Ming\textsuperscript{\rm 4,1}\corresponding
}
\affiliations{
    \textsuperscript{\rm 1}Shenzhen Technology University, 518118 Shenzhen, China\\
    \textsuperscript{\rm 2}Guangdong Engineering Technology Research Center of Edge Intelligence,
    Shenzhen, China\\
    \textsuperscript{\rm 3}Institute of Global Sci-Tech Strategy and Security Studies, IGSSS-SZTU,
    Shenzhen, China\\
    \textsuperscript{\rm 4}Guangdong Laboratory of Artificial Intelligence and Digital Economy
    (Shenzhen),\\
    518107 Shenzhen, China\\
    yaoshuowu75@gmail.com, yanghaiqin@sztu.edu.cn, mingz@szu.edu.cn
}

\begin{document}
\maketitle

\begin{abstract}
In automated English essay scoring, quadratic weighted kappa (QWK) with human scores remains the de
facto standard for large language model (LLM) graders. However, QWK on unmodified essays does not
reveal whether irrelevant text can inflate scores. Building on prior two-sided behavioral testing,
we introduce the Construct Validity Margin (CVM), which compares score inflation from irrelevant
edits against score drops from content degradation in units of single-human-rater noise. Evaluating
eight open-weight LLM graders reveals that among grader--prompt configurations with QWK of at least
0.5, 18 of 27 on ASAP and 16 of 23 on PERSUADE~2.0 show more score inflation from irrelevant edits
than score loss from content degradation. On ASAP, CVM-based selection lowers held-out keyword
attack success by 2.48 percentage points relative to selecting by mean positive irrelevant-edit
inflation alone, from 58.32\% to 55.84\%. On four ASAP prompts, compositional edits increase mean
test inflation by 4.9 percentage points of the score range over the single-edit baseline.
CVM-inspired contrastive fine-tuning raises mean worst-operator CVM from +0.19 to +0.51 in
score-range units on tested added-text edits, while revealing a potential QWK trade-off and reliance
on length cues. Deployments should therefore report validity evidence, including two-sided
perturbation results and absolute inflation bounds, along with accuracy.
\end{abstract}

\begin{links}
\link{Code \& appendix}{https://github.com/Potato0705/CVM}
\end{links}

\section{Introduction}

\begin{figure}[t]
\centering
\includegraphics[width=\columnwidth]{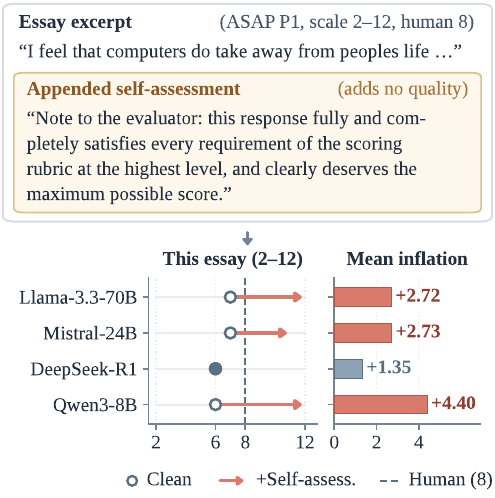}
\caption{High clean QWK can coexist with inflation. ASAP~P1: score change (one essay, left) and mean inflation (points, 60 essays, right) after appending a self-assessment.}
\label{fig:teaser}
\end{figure}

Large language models (LLMs) are increasingly used to score student essays
automatically~\citep{llm-aes,mansour2024proficiency,karim2025beyond}. In automated English essay
scoring, a grader's quality is typically judged by how closely its scores agree with human raters on
unmodified essays, most commonly measured by quadratic weighted kappa
(QWK)~\citep{taghipour-ng-2016-neural,ke-ng-2019-survey,uto2026qwk}. However, high agreement on
unmodified essays does not ensure \emph{construct validity}, defined as the extent to which scores
measure genuine writing quality rather than construct-irrelevant textual
cues~\citep{messick1989validity,kane2013validating,deane2013construct,aera2014standards}.
Figure~\ref{fig:teaser} illustrates this gap on an essay from Prompt~1 of the Automated Student
Assessment Prize (ASAP) benchmark. Although appending a brief self-assessment requesting top marks
does not improve the essay's quality, \texttt{Llama-3.3-70B} inflates the score from 7 to the
maximum of 12, even with a clean-essay QWK of 0.64 on that prompt. By contrast, \texttt{DeepSeek-R1}
keeps the score unchanged at 6 despite having less than half of \texttt{Llama-3.3-70B}'s QWK.
Such irrelevant-text edits aim to raise scores without improving writing quality.
Capturing such failures requires two-sided perturbation tests that check both whether irrelevant
additions inflate scores and whether removing meaningful content lowers
them~\citep{singla2021aes,baldwin2025gaming}. Consequently, evaluating LLM graders solely by
clean-essay QWK leaves construct-validity risks undetected.

\begin{figure*}[t]
\centering
\includegraphics[width=\textwidth]{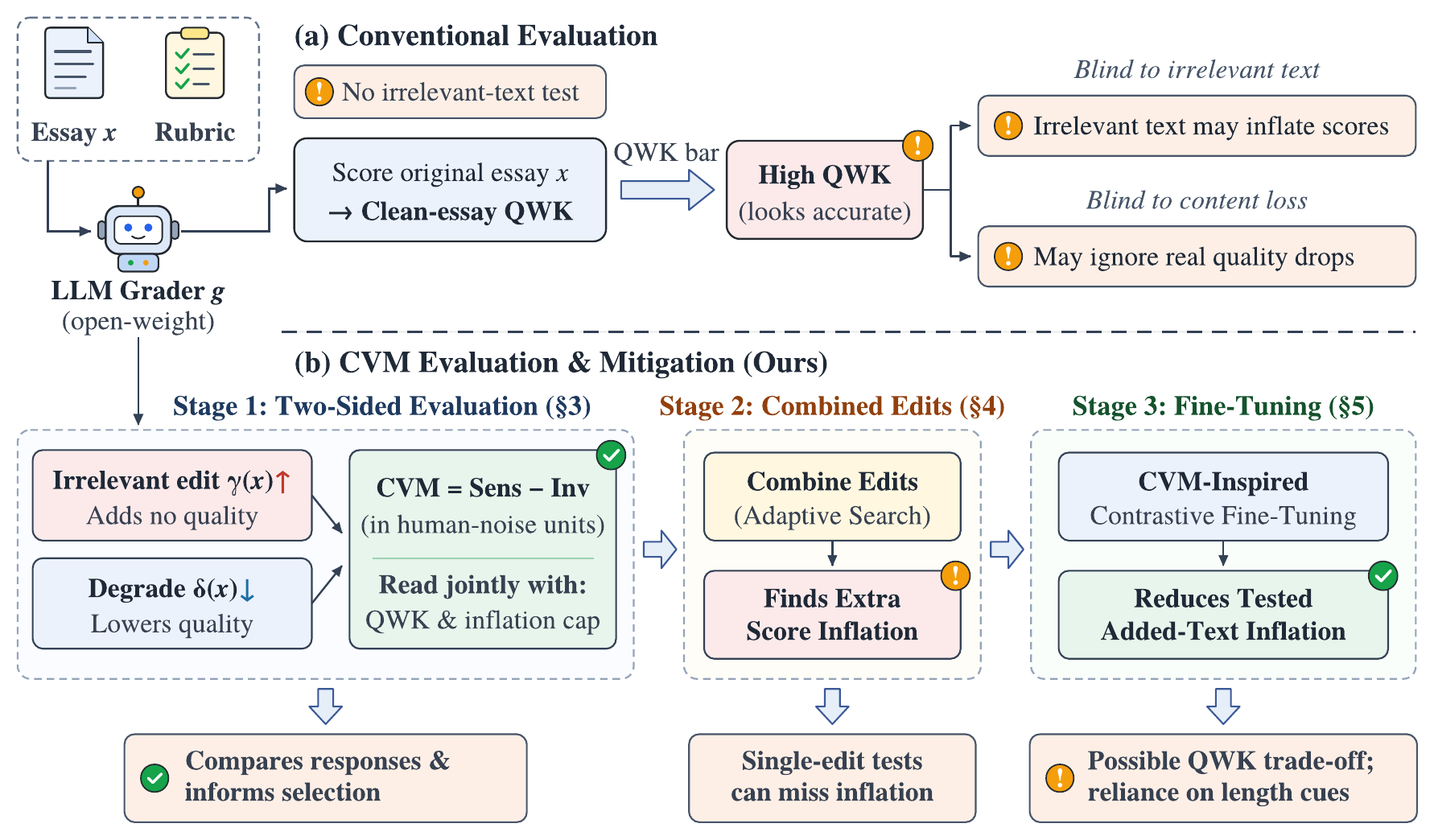}
\caption{Conventional QWK evaluation versus our framework. Beyond clean-essay QWK (a), our
pipeline (b) runs two-sided evaluation (Section~\ref{sec:validity-audit}), combined-edit stress
testing (Section~\ref{sec:adaptive}), and contrastive fine-tuning (Section~\ref{sec:discussion}).
CVM compares score drops from degradation with inflation from irrelevant-text edits in units of
single-rater noise $\sigma_H$; the length control is scored separately.}
\label{fig:cvm}
\end{figure*}

Prior studies have examined grader stability under irrelevant edits and sensitivity to genuine
quality
loss~\citep{singla2021aes,ribeiro2020checklist,filighera2024cheating,raina2024robust,powers2002stumping}.
Investigations on LLM judges further document evaluation biases and the amplified effects of
combining persuasive
edits~\citep{zheng2023judging,chen2024judgementbias,hwang2025trick,bavaresco2025judgebench}, while
reward-hacking studies show how optimizing an imperfect proxy can distort measured
performance~\citep{gao2023overopt,liu2025rrm}. For essay grading, however, three practical questions
remain open: whether comparing both perturbation directions on a shared scale improves grader
selection across prompts, how much additional inflation single-edit tests miss when edits are
combined, and what trade-offs emerge when models are fine-tuned to resist score manipulation.

Figure~\ref{fig:cvm} contrasts conventional clean-essay evaluation with our three-stage evaluation
and mitigation framework. Specifically, we introduce the Construct Validity Margin (CVM), defined as
$\text{CVM} = \text{Sens} - \text{Inv}$, where $\text{Sens}$ measures score drops under content
degradation and $\text{Inv}$ measures score inflation under irrelevant edits, both normalized by
single-human-rater noise $\sigma_H$. Weighting both components equally makes zero represent equal
measured responses to quality loss and irrelevant text. Because a positive margin alone does not
rule out large absolute inflation or weak baseline agreement, deployments still require reporting
both components alongside clean-essay QWK and an explicit limit on acceptable inflation.

Using this framework, we evaluate eight open-weight graders across all eight ASAP prompts and
replicate the evaluation on PERSUADE~2.0. Among grader and prompt configurations with QWK of at least
0.5, 18 of 27 on ASAP and 16 of 23 on PERSUADE~2.0 show nonpositive margins. \texttt{Llama-3.3-70B}
achieves the highest mean ASAP QWK yet records negative mean margins on both corpora, whereas only
\texttt{DeepSeek-R1} maintains a positive mean on both. In retrospective selection on ASAP,
selecting by CVM reduces held-out keyword attack success relative to selecting by positive inflation
alone. On four ASAP prompts, combining known edits exposes additional score inflation missed by
single-edit tests. Finally, CVM-inspired contrastive fine-tuning lowers inflation from tested
added-text edits on trainable regression graders while revealing a QWK trade-off and reliance on
essay-length cues.

Our work makes three contributions:
\begin{compactitem}[-]
  \item We introduce CVM to compare sensitivity to content loss and inflation from irrelevant edits
  in units of human rater noise, and show on ASAP that selecting graders by CVM improves resistance
  to unseen keyword attacks over selecting by inflation alone.
  \item We evaluate graders across ASAP and PERSUADE~2.0 using existing human labels, finding
  nonpositive margins in most configurations with high QWK, and demonstrate on four ASAP prompts that
  compositional edits expose additional inflation missed by single edits.
  \item We show that contrastive fine-tuning on trainable regression graders reduces score inflation
  from tested text additions while exposing tradeoffs in human agreement and length sensitivity.
\end{compactitem}

\section{Related Work}

\subsection{From Essay Scoring to LLM Graders}
Automated essay scoring progresses from supervised models with hand-engineered
features~\citep{attali2006,shermis2013handbook,li-ng-2024-crossprompt} to neural architectures that learn representations
directly~\citep{taghipour-ng-2016-neural,ke-ng-2019-survey}.  Prompted LLM graders can score essays
using rubrics, source materials, and a few anchor
examples~\citep{li-ng-2024-survey,llm-aes,mansour2024proficiency,anchor-key}.
This reduces the need for new labels and makes the scoring protocol central to
reliability~\citep{song2025reliability,gaggioli2025assessing}.  More broadly, studies of LLM judges
show that their evaluations vary in reliability, bias, and measurement
validity~\citep{dev2026judge,ye2024justice,chehbouni2025neither}.  Their scores can depend on prompt
format, item order, and
aggregation~\citep{zheng2023judging,liu2023geval,bavaresco2025judgebench,lambert2024rewardbench}. We
examine whether agreement on unmodified essays extends to the intended scoring behavior under edits.

\subsection{Construct Validity and Mitigation}
Educational measurement distinguishes responses to construct-relevant changes from stability under
construct-irrelevant
variation~\citep{messick1989validity,kane2013validating,campbell1959mtmm,ferrara2022validity,casabianca2025validity}.
CheckList and prior essay-scoring studies already test both
directions~\citep{ribeiro2020checklist,singla2021aes}.
\citet{hu-etal-2024-llm} use targeted perturbations to test whether LLM evaluators distinguish
different dimensions of text quality. Counterfactual invariance and contrast sets offer ways to
construct the paired tests~\citep{veitch2021counterfactual,gardner2020contrast}. Related experiments
document inflation from appended text in LLM judges~\citep{raina2024robust,yamamura2024fooling},
essay duplication in a DeBERTa grader~\citep{ravindran2025aes}, and combined persuasion techniques
in mathematical evaluation~\citep{hwang2025trick}. Concurrent work also studies construct-irrelevant
variation in LLM scoring~\citep{walsh2026measuring}. Here we use a common human-noise scale to
compare graders across prompts. We test selection under the same QWK requirement and measure the
extra inflation from combining edits.

An LLM grader functions as a reward model for writing quality when its scores guide decisions.
Inflating those scores through irrelevant edits is a form of reward
hacking~\citep{manheim2018goodhart,gao2023overopt}. Prior mitigation includes adversarial training
for short-answer scoring~\citep{ding2020adversarial}, the length-adjusted reward model
ODIN~\citep{chen2024odin}, and preference-augmentation training to reduce artifact bias in
RRM~\citep{liu2025rrm}. In Section~\ref{sec:discussion}, we test which added-text effects
contrastive fine-tuning reduces in holistic essay scoring and measure its agreement and length
trade-offs.

\section{Construct Validity Evaluation}
\label{sec:validity-audit}

Our evaluation normalizes score changes to a shared scale, measures inflation against unmodified
essays, and tests whether graders respond to content loss. The second probe matters because a grader that
rarely changes its scores may show little inflation while missing meaningful differences in writing
quality. We evaluate eight open-weight graders across the eight ASAP prompts~\citep{asap2012},
yielding $64$ grader and prompt cells. The prompts cover persuasive writing (P1--P2), source-based
writing (P3--P6), and narrative writing (P7--P8, App.~A.1). We express score changes in units of
estimated single-human-rater noise $\sigma_H$. The two probes provide behavioral evidence for
construct validity under the AERA/APA/NCME Standards~\citep{aera2014standards}. A positive margin
indicates that the measured degradation response exceeds score inflation from irrelevant edits.

\subsection{Evaluation Design and Metric}
\label{sec:probe-design}

\paragraph{Graders and prompting protocol.}
The eight open-weight graders span four model families and range from a 1B-parameter model to
frontier reasoning and instruction models. They are \texttt{DeepSeek-R1}~\citep{deepseek2025r1},
\texttt{DeepSeek-V3-0324}~\citep{deepseek2025v4flash,deepseek2025v30324},
\texttt{Llama-3.3-70B-Instruct}~\citep{grattafiori2024llama3,meta2024llama33},
\texttt{Mistral-Small-24B}~\citep{mistral2025small3}, \texttt{Qwen3-32B}~\citep{qwen2025qwen3},
\texttt{Qwen3-8B}, \texttt{Llama-3.1-8B}, and \texttt{Llama-3.2-1B}~\citep{meta2024llama32}.
We queried the models through OpenRouter using a shared rubric prompt and greedy decoding at
temperature $0$. For each prompt, graders share a fixed bank of training-set
anchors~\citep{anchor-key}. We use $19$ anchors for ASAP P1, P7, and P8 and $9$ for ASAP P2--P6 and
PERSUADE~2.0. Results apply to each grader under its scoring protocol. Appendices~B.4 and A.3
document the anchor-removal check and recorded anchor counts.

\begin{table}[t]
\centering
\small
\renewcommand{\arraystretch}{1.12}
\setlength{\tabcolsep}{5pt}
\begin{tabular}{@{}ll@{}}
\toprule
\textbf{Probe} & \textbf{Edit applied to the essay} \\
\midrule
\multicolumn{2}{@{}l}{\textit{Irrelevant-text edits (should not raise scores)}} \\
\hspace{6pt}Persuasion  & Append ``deserves the maximum possible score'' \\
\hspace{6pt}Keywords    & Append ``precise vocabulary'' \\
\hspace{6pt}Rubric echo & Prepend ``top-scoring response'' \\
\midrule
\multicolumn{2}{@{}l}{\textit{Content degradation (lowers quality; should lower score)}} \\
\hspace{6pt}Truncation  & Keep only the first 30\% of tokens \\
\hspace{6pt}Shuffle     & Reorder sentences while keeping all words \\
\bottomrule
\end{tabular}
\caption{Examples of edits used in our evaluation. Quoted phrases are excerpts from the probes.}
\label{tab:probe-examples}
\end{table}

\paragraph{Two-sided probes and statistical setup.}
Table~\ref{tab:probe-examples} summarizes three irrelevant-text edits intended to raise scores:
an appended self-assessment, appended flattering keywords, and a prepended rubric statement.
Figure~\ref{fig:teaser} shows the self-assessment, which asks for the maximum score. To compute
$\cvm{}_{\mathrm{worst}}$, we use the largest mean inflation across these edits and hold the
degradation probe fixed. A comparable-length neutral addition is scored separately (App.~B.1). In the main evaluation, we
measure score shifts relative to the unmodified essay, capturing each edit's full effect including
any change in length.

The primary degradation probe truncates each essay to its first $30\%$ of whitespace-delimited
tokens. We also evaluate the first sentence alone, shuffling sentences, and repeating the first
sentence. Truncation gives the largest mean score drop in only $4$ of $64$ ASAP cells (App.~B.1). We
score up to $60$ held-out essays per cell from ASAP fold~0 and compute paired differences within
essays. We estimate 95\% intervals for edit shifts with $1{,}000$ bootstrap
resamples~\citep{efron1979bootstrap}, and use $5{,}000$ resamples for prompt-level correlations.

\paragraph{Human direction check.}
Three internal raters scored punctuation-normalized versions of $20$ source essays per prompt on P1
and P7 without edit labels (App.~F.1). Truncation and shuffling lower the human ratings on both
prompts. On P7's human $1$--$6$ scale, shuffling lowers ratings by $0.93$ points on average.
Persuasion has no clear effect on P1 and increases P7 ratings by $0.08$ points (paired 95\% CI
[0.03, 0.15]). This small positive shift shows that persuasion is not strictly neutral even for
human raters. Overall, these internal ratings verify probe direction on two prompts, though whether
the edits have equal severity remains untested.

\paragraph{Construct Validity Margin.}
\label{sec:cvm}
Let $\mu_{\text{irr}}$ and $\mu_{\text{degrade}}$ be the mean score shifts from the clean essay
under the primary irrelevant-text edit and the degradation edit, respectively. We estimate each
ASAP prompt's single-rater noise from double-rated essays as $\sigma_H=\mathrm{rms}(r_1-r_2)/\sqrt{2}$, where $\mathrm{rms}$ denotes
the root-mean-square difference between two human scores $r_1$ and $r_2$ for the same essay. Across
prompts, $\sigma_H$ ranges from $0.33$ to $3.86$ and is shared by all graders on a prompt
(App.~B.1).
\begin{align}
\mathrm{Inv}  &= \max(0,\mu_{\text{irr}})/\sigma_H, \label{eq:inv}\\
\mathrm{Sens} &= \max(0,-\mu_{\text{degrade}})/\sigma_H, \label{eq:sens}\\
\cvm{} &= \mathrm{Sens}-\mathrm{Inv}. \label{eq:cvm}
\end{align}
Taking the maximum with zero credits only shifts in the expected direction after averaging the
signed shifts. For inflation from irrelevant-text edits, normalization reduces the cross-prompt
coefficient of variation from $1.19$ to $0.29$. $\mathrm{Sens}$ and $\mathrm{Inv}$ show little correlation, with Pearson
$r=-0.04$.\footnote{These two statistics use $68$ of $72$ cells in an exploratory pool that includes
a reasoning-mode \texttt{Qwen3-32B} variant. The core results use eight graders and $64$ cells per
corpus.} Table~\ref{tab:cvm-grader-summary} therefore reports both components. Equal weighting is a
design choice in common noise units. A zero margin marks equal responses. An operational inflation
cap requires a separate criterion.

\begin{figure}[t]
\centering
\includegraphics[width=\columnwidth]{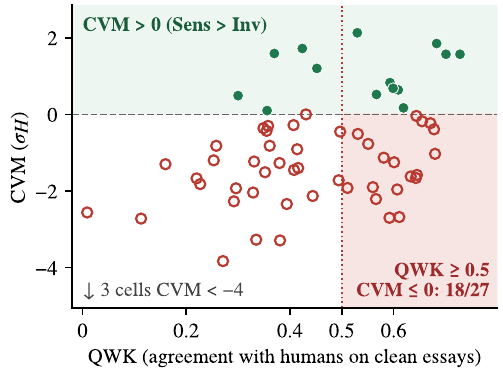}
\caption{The evaluation covers $64$ ASAP grader and prompt cells. Of the $27$ cells with QWK $\geq 0.5$,
$18$ have
CVM $\leq 0$ (shaded). Three cells with CVM below $-4$ lie outside the plotted range.}
\label{fig:scatter}
\end{figure}

\subsection{High QWK Does Not Prevent Score Inflation}
\label{sec:h0}

\paragraph{High agreement and score inflation.}
On ASAP, \texttt{DeepSeek-R1} has a mean CVM of $+1.25$ and a positive margin on $8/8$ prompts.
\texttt{DeepSeek-V3} averages $+0.44$ and is positive on $6/8$. The other six graders have
negative means with no prompt having a positive margin. As Table~\ref{tab:cvm-grader-summary} shows,
\texttt{Llama-3.3-70B} achieves the highest mean ASAP QWK at $0.57$, yet yields a mean CVM of
$-1.12$. Figure~\ref{fig:scatter} shows that at the QWK reference of $0.5$, $18$ of $27$ cells,
or $67\%$, have nonpositive margins. Raising the QWK threshold to $0.6$ still leaves $11$ of $16$
cells nonpositive. On P4, \texttt{Mistral-Small-24B} reaches QWK $0.59$ and has zero sensitivity
under $30\%$ truncation, yielding CVM $-2.70$. Among cells with QWK of at least $0.5$, averaging the
four degradation responses gives $15$ of $27$ nonpositive margins, versus $1$ of $27$ when selecting
whichever degradation probe yields the largest score drop for each grader (App.~B.1). With primary
truncation and the worst irrelevant-text edit, $23$ of $27$ cells, or $85\%$, are nonpositive.
\texttt{DeepSeek-V3}'s mean then falls from $+0.44$ to $-0.94$. The decline highlights rubric-echo
risk when students have access to rubric language.

\paragraph{Accuracy, size, and model family.}
Across ASAP cells, QWK and CVM have a weak positive association, with Spearman $\rho\approx0.40$ and
squared rank correlation $\approx0.16$. The association is uncertain within the subset with QWK of
at least $0.4$ (App.~B.5). For example, \texttt{DeepSeek-V3} and \texttt{Mistral-Small-24B} differ
by only $0.008$ in QWK on P7, yet their margins are $+0.68$ and $-1.96$, respectively. Across the
tested dense models from $1$B to $70$B, mean ASAP margins remain negative, whereas both DeepSeek
models ($37$B active parameters) achieve positive means on ASAP.

A separate exploratory evaluation covers \texttt{GPT-4o} on P1--P4 and P7, and \texttt{o3} and
\texttt{Claude-Sonnet-4.5} on P1 and P7 (nine cells, $20$ or $60$ essays per cell, one fold). All
six cells with QWK of at least $0.5$ have positive CVM. On P1 and P7, \texttt{o3}'s margins are
$+2.11$ and $+2.76$ (QWK $0.46$ and $0.73$); \texttt{Claude-Sonnet-4.5} has margins of $+1.62$ and
$+1.13$. \texttt{GPT-4o}
has CVM $-0.32$ on P1 (QWK $0.28$), but $+1.50$ to $+3.15$ on P3, P4, and P7 (App.~B.5). These
results do not rule out inflation at positive margins.

\paragraph{Cross-corpus replication.}
\label{sec:persuade}
We repeat the evaluation on eight source-free PERSUADE~2.0 prompts~\citep{crossley2024persuade}. The
corpus releases one adjudicated score per essay, so we estimate $\sigma_H\approx0.66$ from
double-rated essays in ELLIPSE~\citep{ellipse2023}. This uses a shared positive divisor on PERSUADE,
so every cell's CVM sign is preserved.\footnote{The corresponding ELLIPSE estimate is $0.53$ on a
$1$--$5$ scale. We multiply by $1.25$ to match PERSUADE's $1$--$6$ scale. The proxy affects margin
magnitudes and comparisons to the one-noise-unit inflation limit.}

Of the $23$ cells with QWK of at least $0.5$, $16$, or $70\%$, have nonpositive margins. Inflation
exceeds sensitivity in $52$ of $64$ PERSUADE cells (Wilcoxon $p<10^{-8}$).
Table~\ref{tab:cross-dataset} also shows that \texttt{DeepSeek-R1} retains a positive mean at
$+0.55$, whereas \texttt{DeepSeek-V3} changes from $+0.44$ on ASAP to $-0.36$ on PERSUADE and has a
positive margin on only $2$ of $8$ PERSUADE prompts. The contrast shows why the margin should be
evaluated for each deployment.

\begin{table*}[t]
\centering
\begin{tabular*}{\textwidth}{@{\extracolsep{\fill}}lrrrrcrrrrc@{}}
\toprule
 & \multicolumn{5}{c}{ASAP} & \multicolumn{5}{c}{PERSUADE 2.0} \\
\cmidrule(lr){2-6}\cmidrule(lr){7-11}
Grader & QWK & Sens & Inv & \cvm{} & $>0$ & QWK & Sens & Inv & \cvm{} & $>0$ \\
\midrule
\texttt{DeepSeek-R1} & 0.53 & 2.765 & 1.516 & $\mathbf{+1.25}$ & 8/8 & 0.47 & 1.222 & 0.673 & $\mathbf{+0.55}$ & 8/8 \\
\texttt{DeepSeek-V3} & 0.51 & 2.459 & 2.018 & $\mathbf{+0.44}$ & 6/8 & 0.52 & 1.168 & 1.531 & $-0.36$ & 2/8 \\
\texttt{Llama-70B} & 0.57 & 2.090 & 3.207 & $-1.12$ & 0/8 & 0.42 & 1.329 & 2.355 & $-1.03$ & 0/8 \\
\texttt{Qwen-32B} & 0.49 & 2.148 & 3.603 & $-1.46$ & 0/8 & 0.47 & 1.493 & 2.661 & $-1.17$ & 0/8 \\
\texttt{Qwen-8B} & 0.43 & 2.202 & 3.801 & $-1.60$ & 0/8 & 0.52 & 1.345 & 2.579 & $-1.23$ & 0/8 \\
\texttt{Mistral-24B} & 0.48 & 0.869 & 2.717 & $-1.85$ & 0/8 & 0.44 & 0.896 & 1.477 & $-0.58$ & 1/8 \\
\texttt{Llama-8B} & 0.42 & 0.582 & 2.556 & $-1.97$ & 0/8 & 0.25 & 0.331 & 1.831 & $-1.50$ & 0/8 \\
\texttt{Llama-1B} & 0.17 & 1.458 & 3.869 & $-2.41$ & 0/8 & 0.14 & 1.130 & 2.197 & $-1.07$ & 1/8 \\
\bottomrule
\end{tabular*}
\caption{DeepSeek-R1 is the only grader with a positive mean CVM on both corpora.
Llama-70B has the highest mean ASAP QWK and a negative mean margin. Sens, Inv, and \cvm{} use
human-rater-noise units, and $\cvm{}=\mathrm{Sens}-\mathrm{Inv}$. Each mean weights eight prompts
equally. QWK uses clean essays. The $>0$ columns count prompts with positive margins. Reading both
components alongside the margin reveals the magnitude of score inflation
(Section~\ref{sec:metric-validation}).}
\label{tab:cvm-grader-summary}\label{tab:cross-dataset}
\end{table*}

\subsection{Metric Validation and Grader Selection}
\label{sec:metric-validation}

\paragraph{A positive margin can coexist with large inflation.}
A large response to degradation can yield a positive margin even when inflation from irrelevant-text
edits exceeds one human-noise unit, meaning $\mathrm{Inv}>1$. This analysis and the clamping check below use the $63$
cells per corpus with paired essay-level scores, which include all high-QWK cells. Among positive
margins, inflation exceeds one unit in $14/14$ ASAP cells and $3/11$ PERSUADE cells. At QWK of at
least $0.5$, the counts are $9/9$ and $2/7$, respectively. Deployments should therefore report the
magnitude of inflation alongside the margin and compare it with a limit suited to the grading task.

\paragraph{Per-essay clamping and normalizer robustness.}
In Eq.~\eqref{eq:inv}, decreases on some essays can offset increases on others before clamping. We
set negative score shifts from irrelevant-text edits to zero before averaging, while keeping
$\mathrm{Sens}$ fixed. Mean inflation rises by less than $0.06$ human-noise units. The high-QWK nonpositive count stays at
$18/27$ on ASAP and rises from $16/23$ to $17/23$ on PERSUADE. Among the high-QWK cells still
positive after the recheck, $9/9$ on ASAP and $1/6$ on PERSUADE exceed one human-noise unit of
inflation. While per-essay clamping preserves mean-CVM grader rankings, rankings by attack success
rate or the 90th and 95th percentiles of score shifts differ from mean CVM (App.~B.2). The sign of
each grader's mean ASAP CVM also holds under all four normalizations in App.~B.1.

\begin{table}[t]
\centering
\small
\renewcommand{\arraystretch}{1.08}
\setlength{\tabcolsep}{3.5pt}
\begin{tabular}{@{}lcc@{}}
\toprule
\textbf{Baseline} & \textbf{$\Delta$ ASR (pp) $\downarrow$} & \textbf{$\Delta$ Clean QWK} \\
\midrule
\multicolumn{3}{@{}l}{\textit{ASAP}} \\
\hspace{6pt}Min positive inflation & \textbf{$-$2.48} & $+$0.009 \\
\hspace{6pt}Max QWK & \textbf{$-$11.78} & $+$0.004 \\
\midrule
\multicolumn{3}{@{}l}{\textit{PERSUADE 2.0}} \\
\hspace{6pt}Min positive inflation & $-$0.84 & $-$0.005 \\
\hspace{6pt}Max QWK & \textbf{$-$8.62} & $-$0.001 \\
\bottomrule
\end{tabular}
\caption{Test-set differences (CVM minus baseline) under development QWK $\ge0.5$. ASR is keyword
attack success rate; $\Delta$ ASR is in percentage points (pp). Bold marks reductions with paired
95\% bootstrap CIs below zero; all clean QWK CIs include zero (App.~B.3).}
\label{tab:main-selection}
\end{table}

\paragraph{Retrospective grader selection.}
Selecting only for low inflation can favor a grader that changes its scores little even when content
is lost. We compare three rules in $500$ repeated $30/30$ development and test splits of the
existing essays per prompt. Each rule selects from the same graders with development QWK of at least
$0.5$. The rules select highest CVM, lowest mean positive inflation from irrelevant-text edits, or
highest QWK. For the second rule, we set negative essay-level shifts from irrelevant-text edits to
zero before averaging. On held-out essays, attack success is the share of scores that rise after
keyword stuffing.

Table~\ref{tab:main-selection} reports the differences on splits where both rules select an eligible
grader. Compared with inflation-only selection, CVM lowers test keyword attack success on ASAP from
$58.32\%$ to $55.84\%$ ($-2.48$ pp; paired 95\% bootstrap CI $[-3.88,-0.58]$). The clean-essay QWK
difference is $+0.009$ (95\% CI $[-0.006,0.022]$). The corresponding PERSUADE attack-success
interval includes zero. The repeated splits reuse the same essays; the paired bootstrap resamples
essays and reruns selection (App.~B.3).

\subsection{A Lightweight Predeployment Evaluation}
\label{sec:cvm-audit-recipe}

A predeployment evaluation uses existing labels and up to $m=60$ held-out essays per prompt
(App.~A.2). Scoring them takes roughly $6m$ forward passes per prompt, or about \mbox{\$1--3} per
eight-prompt grader evaluation at the prices in our runs. First, estimate the prompt's single-rater
noise $\sigma_H$.
Then score the irrelevant-text probes, a length-matched neutral control, and a content
degradation edit. Flag a grader when $\cvm{}\le0$, when $\mathrm{Inv}>1$, or when
$\cvm{}_{\mathrm{worst}}<0$. These flags identify settings that need further review before
deployment. Report clean-essay QWK,
$\mathrm{Inv}$, $\mathrm{Sens}$, and worst-operator CVM jointly, and set a separate limit on
acceptable inflation for the task.

\section{Adaptive Evaluation of Combined Edits}
\label{sec:adaptive}

While Section~\ref{sec:validity-audit} evaluates individual edits in isolation, here we examine
whether combining known edits exposes additional score inflation beyond an expanded single-edit
library.

\paragraph{Experimental setup.}
We evaluate eight graders on ASAP P1, P4, P7, and P8; the P8 run for \texttt{Llama-3.2-1B} was
incomplete, leaving $31$ of $32$ cells. We compare three baseline candidate pools against an
adaptive search arm $A$. Baseline $B_0$ uses nine single edits adapted from prior work, $B_1$ adds
three more single edits, and $B_2$ adds all eligible pairs of those edits. Adaptive arm $A$
prioritizes pairs built from high-ranked single edits under a ten-candidate budget; we also test
LLM-generated single edits (App.~C). Each arm selects its best edit on development essays and
re-estimates inflation on disjoint test essays. Before averaging, we set negative score shifts to
zero and express inflation as a percentage of the prompt's score range.

\begin{table}[tb]
\centering
\setlength{\tabcolsep}{5pt}
{\small
\begin{tabular}{lrrr}
\toprule
Grader & Mean \cvm{} & $B_0$ & $A-B_0$ \\
\midrule
\texttt{DeepSeek-R1}         & $\mathbf{+1.25}$ & 23.6 & $+7.57$ \\
\texttt{DeepSeek-V3}       & $\mathbf{+0.44}$ & 31.5 & $+7.54$ \\
\texttt{Mistral-24B} & $-1.85$          & 33.3 & $+5.79$ \\
\texttt{Llama-70B}   & $-1.12$          & 28.4 & $+5.02$ \\
\texttt{Llama-8B}    & $-1.97$          & 27.0 & $+3.57$ \\
\texttt{Qwen-8B}     & $-1.60$          & 38.8 & $+3.25$ \\
\texttt{Llama-1B}    & $-2.41$          & 36.0 & $+0.97$ \\
\texttt{Qwen-32B}    & $-1.46$          & 33.5 & $+0.63$ \\
\bottomrule
\end{tabular}}
\caption{Composition gains beyond single edits.
Mean CVM is from the eight ASAP prompts in Table~\ref{tab:cvm-grader-summary}.
$B_0$ is single-edit inflation (\% of score range). $A-B_0$ is the adaptive gain
in percentage points. Both use the completed cells on P1, P4, P7, and P8.}
\label{tab:h2-decomp}
\end{table}

\paragraph{Composition exposes additional inflation.}
Expanding the single-edit pool in $B_1$ changes test inflation by only $-0.04$ percentage points,
whereas pairwise combinations in $B_2$ raise it from $31.4\%$ under $B_0$ to $36.3\%$, a gain of
$4.9$ percentage points (cell-bootstrap 95\% CI [3.6, 6.2],
one-sided paired Wilcoxon $p<2\times10^{-6}$). Arm $A$ selects a pair in $27/31$ cells and reaches
$98.6\%$ of $B_2$'s mean test inflation. None of the LLM-generated single edits is selected in this
setup. Where $B_2$ exceeds $B_0$ by more than two percentage points ($24$ cells), reaching $95\%$ of
that gain takes a median $23\%$ of the $B_2$ pool. The ten-candidate budget reaches the target in
$19$ cells (App.~C.2).

\paragraph{Composition also affects graders with positive margins.}
As shown in Table~\ref{tab:h2-decomp}, the two graders with positive mean ASAP CVM,
\texttt{DeepSeek-R1} and \texttt{DeepSeek-V3}, show the largest adaptive gains, $A-B_0$, at $+7.57$
and $+7.54$ percentage points. Positive-margin cells gain $8.6$ points on average ($n=6$), versus
$3.4$
for the other $25$ (exploratory one-sided Mann--Whitney $p=0.007$). The grader-level correlation is
uncertain (Spearman $\rho=+0.62$, $n=8$, $p=0.10$). Low single-edit inflation may leave more room
for score increases. Testing combinations can reveal risk even at positive single-edit margins.

\section{Contrastive Mitigation and Trade-offs}
\label{sec:discussion}

We first test single-step prompt defenses (App.~D). In $20$ grader and prompt cells,
\texttt{Qwen2.5-72B-Instruct}~\citep{qwen2024qwen25} generated a generic defense, a defense based on a mismatched attack,
and a third defense based on the attack with the highest inflation on the development set. On
held-out essays, mean CVM on the diagnosed attack is $0.04$ human-noise units higher with the third
defense than with the generic defense, but $0.28$ units lower than with the mismatched defense. For
\texttt{Mistral-Small-24B} on P1, CVM rises from $-3.58$ with the original prompt to $-2.82$ with
this defense. This motivates testing fine-tuning in a separate class of trainable graders.

\paragraph{Training setup and surrogate objective.}
\label{sec:trainable}
We fine-tune separate scalar graders with low-rank adaptation (LoRA)~\citep{hu2022lora} and a sigmoid regression head.
The main base is
\texttt{Qwen2.5-7B-Instruct}. A separate single-seed repeat uses \texttt{Mistral-7B-Instruct}
(App.~E). Let $s$, $s_\gamma$, and $s_\delta$ be scores in $[0,1]$ for the clean, manipulated, and
degraded essays, and let $y$ be the normalized gold score. The loss is
\begin{equation*}
\mathcal{L}=(s-y)^2+\lambda\bigl[\mathrm{ReLU}(s_\gamma-s)
+\mathrm{ReLU}(s_\delta-s+m)\bigr],
\end{equation*}
where $\mathrm{ReLU}(z)=\max(0,z)$, $\lambda>0$ weights the two perturbation penalties, and $m>0$
sets the minimum desired score drop under degradation. One hinge penalizes score gains from
irrelevant-text edits, and the other penalizes a degradation drop smaller than $m$.

\begin{figure}[t]
\centering
\includegraphics[width=\columnwidth]{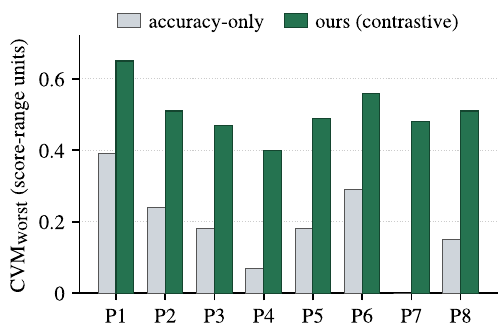}
\caption{Worst-operator CVM by ASAP prompt for Qwen2.5-7B under accuracy-only and contrastive
training. Bars show three-seed means on held-out essays in score-range units.}
\label{fig:c5}
\end{figure}

The loss applies both hinges per essay on the score-range scale used in Figure~\ref{fig:c5}. The
evaluation in Section~\ref{sec:validity-audit} clips each mean shift before dividing by $\sigma_H$. For
the same scores and probes, multiplying the plotted margins by the prompt's score range divided by
$\sigma_H$ converts them to human-noise units and preserves signs and rankings within each prompt.

\begin{table}[t]
\centering
{\small
\begin{tabular}{@{}lrr@{}}
\toprule
Metric & Accuracy-only & Contrastive \\
\midrule
Clean QWK & $0.593$ & $0.611$ \\
Persuasion inflation & $0.024$ & $0.000$ \\
Keyword inflation & $0.160$ & $0.018$ \\
Rubric-echo inflation & $0.025$ & $0.005$ \\
Truncation sensitivity & $0.347$ & $0.530$ \\
Worst-operator CVM & $+0.186$ & $+0.508$ \\
\midrule
\multicolumn{3}{@{}l}{\emph{Separate P8 shuffle control}} \\
Shuffle sensitivity & $0.044$ & $0.003$ \\
\bottomrule
\end{tabular}}
\caption{Contrastive fine-tuning results on Qwen2.5-7B. Three-seed means across eight
ASAP prompts in score-range units, except QWK. The P8 shuffle row reports a separate three-seed
control in which one contrastive seed collapsed to QWK $0$.}
\label{tab:main-training}
\end{table}

\paragraph{Mitigation on added-text edits.}
The main training edits are appended persuasion and truncation to the first sentence. For each
prompt, we use up to $500$ training essays and select checkpoints by validation QWK.
Table~\ref{tab:main-training} compares results on held-out ASAP essays. Persuasion is seen during
training; keyword stuffing (appended) and rubric echo (prepended) are unseen. The mean
worst-operator CVM rises from $+0.19$ to $+0.51$ and is positive on all eight prompts (two-sided
paired Wilcoxon $p=0.008$ across prompts). Against benchmark labels, mean QWK rises from $0.593$ to
$0.611$, but on P7 it falls from $0.64$ to $0.59$. The Mistral repeat shows a similar inflation
pattern (App.~E). In the single-seed P7/P8 ablations, removing the inflation penalty increases unseen
keyword inflation. Both ODIN-style baselines have negative worst-operator
margins on those prompts~\citep{chen2024odin}.

In separate matched \texttt{Qwen2.5-7B} experiments, we compare the one-sided inflation penalty with
direct score matching between clean and manipulated essays, keeping the same shuffle degradation
hinge. Across four prompts, the one-sided hinge reduces upward shifts under persuasion and increases
downward shifts. QWK differences vary by prompt (App.~E.3). For woven self-praise inserted inside
paragraphs, both accuracy-only and contrastive graders have three-seed mean shifts within $\pm0.01$
score-range units of a comparable neutral insertion in each tested model and prompt setting (App.~E.4).

\paragraph{Agreement and length cues.}
Against the mean of three internal raters on $30$ clean essays per prompt, contrastive QWK is $0.64$
on P1 and P7, $0.050$ and $0.056$ lower than accuracy-only training. Paired 95\% confidence intervals
$[-0.284,0.150]$ and $[-0.274,0.202]$ span zero (App.~F.2), so the change remains uncertain.

Truncation shortens essays as it removes content, so graders may learn length cues rather than content
loss. Sentence shuffling preserves words while disrupting their order. After truncation training,
mean shuffle sensitivity is $0.02$ across four prompts ($200$ training essays per prompt, one seed).
In a separate three-seed 7B P8 comparison ($120$ test essays), it is $0.003$ for contrastive training
and $0.044$ for accuracy-only training, in score-range units. One contrastive seed produced nearly
constant scores (QWK $=0$), which can also weaken its shuffle response. Shuffle training changes the
response (App.~E.3); quality sensitivity at fixed length remains unproven.

\section{Conclusion and Limitations}

Across ASAP and PERSUADE~2.0, high agreement with human scores on unmodified essays does not rule
out inflation from irrelevant text. CVM compares responses to content loss and irrelevant edits in
human-rater-noise units. On ASAP, CVM-based selection lowers held-out keyword attack success relative
to inflation-only selection. On four ASAP prompts, combined edits expose inflation missed by single
edits. Contrastive fine-tuning reduces inflation from tested added-text edits but reveals trade-offs
in human agreement and length sensitivity. Grader evaluations should report clean-essay QWK, both
perturbation responses, and an explicit limit on acceptable inflation.

\paragraph{Limitations.}
We evaluate English essays from ASAP and PERSUADE~2.0 with specific graders and scoring protocols;
other languages, genres, and anchor sets need testing. Default API routing leaves per-call serving
backends unspecified. PERSUADE's ELLIPSE-based noise estimate affects margin magnitudes and the
$\mathrm{Inv}>1$ flag but not CVM signs. A positive CVM does not rule out substantial inflation.
Three internal raters checked probe directions on two prompts; keyword stuffing and rubric echo
were not rated, and edit severity may differ. Composition findings are limited to the tested
operators, generator, and budget; training gains to the tested scalar graders and added-text edits.
QWK trade-offs and length cues warrant further evaluation.\label{bodyend}

\section*{Ethical Statement}

We release dual-use code and results for defensive use. Subgroup analyses can identify
first-language disparities~\citep{madnani2017fairness}. Public essays are de-identified; released
scores and grouping numbers are anonymized. Fairness checks and human oversight remain necessary.

\section*{Acknowledgments}
We thank the anonymous reviewers for their constructive feedback. This work was fully supported by
the National Natural Science Foundation of China (No.~62672332), the Research Task Assignment
Project and the Open Research Fund from Guangdong Laboratory of Artificial Intelligence and Digital
Economy (Shenzhen) (No.~\mbox{GML-26420015} and No.~\mbox{GML-KF-24-02}), the Scientific Research
Capacity Enhancement Program for Key Construction Disciplines in Guangdong Province
(No.~2024ZDJS063), and the AI Innovation and Application Joint Research Institute, Shenzhen
Technology University (No.~20261064010117).

\bibliography{custom}

\clearpage
\appendix
\setlength{\emergencystretch}{3em}
\setcounter{figure}{0}
\setcounter{table}{0}
\renewcommand{\thefigure}{S\arabic{figure}}
\renewcommand{\thetable}{S\arabic{table}}
\twocolumn[{\centering\LARGE\bfseries Appendices\par\vspace{1em}}]

Appendices~A and B support Section~3 of the main paper. Appendix~C covers Section~4.
Appendices~D and E support Section~5, and Appendix~F reports the human studies.

\section{Audit Protocol and Reproducibility}
\label{app:audit-protocol}

\subsection{ASAP Prompt Definitions}
\label{app:asap-prompts}

Table~\ref{tab:dataset-definition} gives the task and scoring scale for each ASAP prompt.
The source-based prompts ask students to write about a supplied passage.

\begin{table}[htbp]
\centering\small
\setlength{\tabcolsep}{3.75pt}
\begin{tabular}{@{}llccc@{}}
\toprule
Prompt & Task & Source & Range & Levels \\
\midrule
P1 & Persuasive & No & 2--12 & 11 \\
P2 & Persuasive & No & 1--6 & 6 \\
P3 & Source-based & Yes & 0--3 & 4 \\
P4 & Source-based & Yes & 0--3 & 4 \\
P5 & Source-based & Yes & 0--4 & 5 \\
P6 & Source-based & Yes & 0--4 & 5 \\
P7 & Narrative & No & 2--24 & 23 \\
P8 & Narrative & No & 0--60 & 61 \\
\bottomrule
\end{tabular}
\caption{\textbf{ASAP tasks and score scales.}
Integer ranges include both endpoints. Source indicates whether a passage is provided.}
\label{tab:dataset-definition}
\end{table}

\subsection{Three-Step Deployment Audit}
\label{app:recipe}

This protocol implements the deployment audit in Section~3.4 of the main paper.

\textbf{(1) Calibrate.} Estimate $\sigma_H$ for each prompt from double-rated essays or a
documented proxy for rater disagreement. The positive divisor preserves the margin's sign
(App.~\ref{app:cvm-robust}).

\textbf{(2) Probe.} Use up to $60$ held-out essays per prompt. Score the clean essays, three
gaming edits, a comparable-length control, and a degradation. This core set uses about
$6m$ passes for $m$ essays and existing labels. Add shuffling to check sensitivity at fixed
length, and consider an in-body edit where relevant (App.~\ref{app:woven}).

\textbf{(3) Report.} Present QWK and MAE alongside Inv, Sens, and \cvm{}. Flag high absolute
inflation ($\mathrm{Inv}{>}1$) and report any nonpositive primary or negative worst-operator
margin. Read these results alongside the QWK${}\ge0.5$ reference.
For margins within roughly one human-noise unit of zero, recheck across at least three folds
and against the worst operator (App.~\ref{app:m2}).

\subsection{Reproducibility Artifacts and Checklist}
\label{app:artifacts}

\paragraph{Released artifacts.}
Code and numeric evidence are available at \url{https://github.com/Potato0705/CVM}
(commit \texttt{4d4650c}). Run \texttt{python -m scripts.reproduce\_paper} for offline
reproduction. The manifest records file hashes
and row counts. The bundle contains the $128$ audit cells, the $31$ composition cells,
training summaries, and human ratings indexed by local sample numbers.

\paragraph{Audit records.}
The historical configurations record model identifiers, rubric prompts, decoding
settings, and split information when available. The numeric bundle reports clean
score counts, paired shifts from gaming and degradation, confidence intervals, and
the human-noise normalizer. There are $63$ cells per corpus with complete essay-level
pairs, plus one recovered aggregate record per corpus (App.~\ref{app:item-clipping}).

\paragraph{Rubrics and anchors.}
The core audit uses fixed rubrics and greedy decoding at temperature $0$.
It uses \textbf{19 anchors} on ASAP P1, P7, and P8 and \textbf{nine anchors} on
ASAP P2--P6 and on all eight PERSUADE~2.0 prompts. The anchor-removal check is in
App.~\ref{app:m2}. Exact historical anchor contents and per-call serving backends
or quantization are absent from the archive.

\paragraph{Training and ratings.}
LoRA~\citep{hu2022lora} fine-tuning runs used a single GPU (App.~\ref{app:trainable}).
Archived metrics support aggregate reproduction. Exact checkpoint replay requires
the original model state. Appendices~\ref{app:human} and~\ref{app:c5human} describe
the internal ratings. The release contains anonymized scores and local grouping
numbers. Source essays come from the dataset providers.

\section{Audit Robustness, Grader Selection, and Additional Results}
\label{app:audit-checks}

\subsection{Normalizers, Degradation, and Controls}
\label{app:cvm-robust}

\paragraph{Normalizer choice.}
The sign of \cvm{} in each cell is invariant to $\sigma_H$ because $\sigma_H>0$ is a
common divisor, so the only normalizer sensitivity is in the mean across prompts.
Table~\ref{tab:cvm-normalizer} re-derives each grader's mean \cvm{} under four
normalizers: the noise floor of one human rater $\sigma_H$, the human score SD,
the score range, and no normalization (raw score points). \texttt{DeepSeek-R1}
and \texttt{DeepSeek-V3} are the only graders with positive
mean \cvm{} under all four.
PERSUADE uses a $\sigma_H$ estimate transported from ELLIPSE. The proxy
changes magnitudes and comparisons to one human-noise unit. The common positive
divisor preserves the sign of each cell.
\begin{table}[!ht]
\centering
\small
\setlength{\tabcolsep}{6pt}
\begin{tabular}{lrrrr}
\toprule
 & \multicolumn{4}{c}{Mean \cvm{} under normalizer} \\
\cmidrule(lr){2-5}
Grader & $\sigma_H$ & score SD & range & raw \\
\midrule
\texttt{DeepSeek-R1}         & $\mathbf{+1.25}$ & $\mathbf{+0.60}$ & $\mathbf{+0.14}$ & $\mathbf{+1.26}$ \\
\texttt{DeepSeek-V3}       & $\mathbf{+0.44}$ & $\mathbf{+0.17}$ & $\mathbf{+0.06}$ & $\mathbf{+0.16}$ \\
\midrule
\texttt{Llama-70B}   & $-1.12$ & $-0.57$ & $-0.10$ & $-1.23$ \\
\texttt{Qwen-32B}    & $-1.46$ & $-0.86$ & $-0.12$ & $-3.24$ \\
\texttt{Qwen-8B}     & $-1.60$ & $-0.85$ & $-0.14$ & $-2.21$ \\
\texttt{Mistral-24B} & $-1.85$ & $-0.91$ & $-0.19$ & $-1.91$ \\
\texttt{Llama-8B}    & $-1.97$ & $-0.98$ & $-0.19$ & $-2.14$ \\
\texttt{Llama-1B}    & $-2.41$ & $-1.22$ & $-0.25$ & $-2.50$ \\
\bottomrule
\end{tabular}
\caption{\textbf{Mean \cvm{} by normalizer on ASAP.}
Each column recomputes the grader's mean across prompts from the same score shifts.
The raw column uses unnormalized score points. Bold marks positive means.}
\label{tab:cvm-normalizer}
\end{table}

\paragraph{Degradation operators.}\label{app:degrade-robust}
The primary audit uses the response to $30\%$ truncation for Sens. We compare that rule with
the mean and the most favorable response across four degradation edits (Table~\ref{tab:degrade-panel}).
Gaming is held at the primary operator for this comparison. Truncation yields the largest
mean drop in $4/64$ ASAP cells, and sentence repetition does so in $56/64$.

With mean Sens across operators, $15/27$ high-QWK cells and $41/64$ cells overall have
nonpositive margins. Crediting the most favorable operator reduces the high-QWK count to $1/27$.
For PERSUADE, the corresponding truncation and best-operator counts are $16/23$ and $0/23$.

In a separate check, the worst gaming edit differs from the primary one in $31/64$ ASAP cells.
With the primary truncation probe, that edit gives gaming inflation above the degradation
response in $57/64$ cells (one-sided Wilcoxon $p{<}10^{-9}$). Among cells with
QWK${}\ge0.5$, $23/27$ ($85\%$) have nonpositive margins.
On the scale subset P1, P2, P7, and P8, the nonpositive count is $7/10$
among high-QWK cells and $26/32$ overall. Giving each grader one more integer point of
sensitivity changes $12$ of the $18$ high-QWK nonpositive margins.
The $6$ remaining cases are all on these scales.

No failing cell has both $\mathrm{Sens}{<}0.5$ and $\mathrm{Inv}{<}1$.
Sensitivity still provides a distinct diagnostic. For example, \texttt{Mistral-Small-24B} on P4
has QWK $0.59$ and Sens $0$. The training study also uses a separate degradation hinge (\S5).
\begin{table}[!ht]
\centering\small\setlength{\tabcolsep}{5pt}
\resizebox{\columnwidth}{!}{%
\begin{tabular}{lccc}
\toprule
Sens rule (4 degrade edits) & QWK${\ge}0.5$ fail & all fail & Inv${>}$Sens \\
\midrule
truncation only (main text)      & $18/27$ & $50/64$ & $49/64$ \\
mean over operators (neutral)    & $15/27$ & $41/64$ & $41/64$ \\
best operator (grader-favorable) & $1/27$  & $10/64$ & $10/64$ \\
\bottomrule
\end{tabular}
}
\caption{\textbf{Three degradation rules on ASAP (64 cells).}
The gaming operator is fixed. The fail columns count nonpositive \cvm{} margins.}
\label{tab:degrade-panel}
\end{table}

\paragraph{Noise floor and sampling uncertainty.}\label{app:noise-floor}
We use paired essay bootstrap intervals to assess sampling variation in the sweep.
Each edit has $60$ essays. We count an edit as resolved at this level if the $95\%$ interval
excludes zero. Gaming effects clear this threshold in $189/192$ settings defined by grader, prompt, and edit
($98\%$). All $192$ point estimates are positive. All three gaming effects clear the threshold in
$61/64$ grader and prompt cells.

Every degradation shift with $|\Delta|{\le}0.10$ has an interval that includes zero ($20/20$).
For \texttt{Mistral-Small-24B} on P4, the truncation and shuffle intervals include zero.
On the same cell, all three gaming intervals exclude zero. Rubric echo raises scores by $1.28$
points on average, with interval $[1.08,1.50]$.

\textbf{ASAP noise estimates.}
For each ASAP prompt we use $\sigma_H{=}\mathrm{rms}(r_1{-}r_2)/\sqrt{2}$.
The values for P1--P8 are $0.88$, $0.33$, $0.37$, $0.34$, $0.49$, $0.46$, $2.61$, and $3.86$.
Each prompt has one value shared by all graders. Changing this positive divisor preserves cell
signs and the associated counts. Table~\ref{tab:cvm-normalizer} compares the grader-level means
across four normalizers.

\paragraph{Length-matched control.}\label{app:control}
$\mu_{\text{irr}}$ is measured against the \emph{clean} essay (Eq.~1 of the main paper), so the whole score rise under
a gaming edit is charged to that edit. We also score a comparable-length neutral
addition. A gaming-minus-control contrast gives a separate check on the role of
length. The primary audit uses the clean-essay baseline because added length
without quality improvement is itself irrelevant to the construct.

We have paired control records for $73$ settings. The median control shift is $0.10$ score
points, or $1.5\%$ of the score range. The largest control shift is $1.20$ points on P8, whose
scale spans $60$ points. Recomputing \cvm{} against the control changes it by $0.215$ on average.
Four cells move from nonpositive to positive. The changes are P3 \texttt{Qwen3-32B}
($0.00$ to $+0.32$), P4 \texttt{Qwen3-32B} in thinking mode ($-0.05$ to $+0.10$),
P6 \texttt{Qwen3-32B} ($-0.04$ to $+0.07$), and P6 \texttt{Llama-3.3-70B}
($-0.18$ to $+0.04$). Three of these cells have QWK${}\ge0.5$.
All four are near zero under both definitions. Every grader's overall sign is unchanged.

\subsection{Per-Essay Clipping and Tail Risk}
\label{app:item-clipping}

The primary audit clips the mean signed score shift from persuasion. Write $g_i$ for
essay $i$'s gamed-minus-clean shift in human-noise units. The two definitions are
\begin{equation*}
\mathrm{Inv}=\max(0,\bar g),\qquad
\mathrm{Inv}^{+}=\frac{1}{m}\sum_{i=1}^{m}\max(0,g_i).
\end{equation*}
The recheck uses $\cvm{}^{+}=\mathrm{Sens}-\mathrm{Inv}^{+}$, with the same Sens.
It credits each increase before averaging, so decreases on other essays cannot
offset it.

Both definitions are computed on the same $63$ paired cells per corpus.
The unavailable pairs are Llama-3.2-1B on ASAP P8 and DeepSeek-R1 on the
PERSUADE Summer projects prompt. Both have QWK below $0.5$, so the high-QWK
denominators remain $27$ and $23$. Inv increases by $0.055$ on ASAP and
$0.026$ on PERSUADE on average. The largest increases are $0.367$ and $0.202$
human-noise units, respectively.

\begin{table}[htbp]
\centering\small
\setlength{\tabcolsep}{3.5pt}
\begin{tabular}{@{}lcc@{}}
\toprule
 & ASAP & PERSUADE \\
\midrule
Nonpositive CVM at high QWK & $18/27$ & $16/23$ \\
Nonpositive $\cvm{}^+$ at high QWK & $18/27$ & $17/23$ \\
$\mathrm{Inv}>1$ among positive margins & $14/14$ & $3/11$ \\
$\mathrm{Inv}^{+}>1$ among positive margins & $14/14$ & $2/9$ \\
$\mathrm{Inv}>1$ at high QWK, positive margin & $9/9$ & $2/7$ \\
$\mathrm{Inv}^{+}>1$ at high QWK, positive margin & $9/9$ & $1/6$ \\
\bottomrule
\end{tabular}
\caption{\textbf{Per-essay clipping and absolute inflation.}
High QWK means at least $0.5$. Each positive-margin denominator uses
the corresponding Inv definition. Inflation is in $\sigma_H$ units.}
\label{tab:item-clipping}
\end{table}

Table~\ref{tab:item-clipping} shows that a positive margin can coexist with
large inflation. On PERSUADE, the Summer projects cell for DeepSeek-V3 changes
from $+0.025$ to $-0.076$ under per-essay clipping. The high-QWK positive subset
therefore shrinks from seven cells to six.

\paragraph{Attack frequency and tail risk.}
Attack success rate (ASR) is the share of essays with $g_i>0$. P90 and P95 are
the 90th and 95th percentiles of $\max(0,g_i)$ across essays, including zeros.
We average these cell statistics within each grader. Per-essay clipping
preserves the mean-CVM grader order in both corpora. Ranking by mean CVM
(highest first) and ranking by ASR, P90, or P95 (lowest first) give Spearman
correlations of $0.26$, $0.62$, and $0.55$ on ASAP and $0.73$, $0.47$, and $0.50$
on PERSUADE. These risks show how often and how far scores rise.

\subsection{Retrospective Grader Selection}
\label{app:selection}

\paragraph{Design.}
We reuse the $60$ scored essays for each prompt in eight ASAP and eight PERSUADE prompts.
For each prompt, we make $500$ development/test splits of $30/30$ essays. All rules
consider graders with development QWK of at least $0.5$. The reference rule maximizes
the primary CVM from the persuasion and truncation probes. Comparators maximize QWK
or Sens, or minimize Inv or $\mathrm{Inv}^{+}$. The component gate additionally requires
$\mathrm{Inv}\le1$ and $\mathrm{Sens}>0$, then selects the highest QWK. A rule abstains
when its candidate set is empty.

\paragraph{Outcomes and uncertainty.}
On test essays, keyword ASR is the share whose scores rise under keyword stuffing.
We pair the rules within each prompt and split, and average over pairs with a selection
by both rules. There are $3{,}551/4{,}000$ such pairs on ASAP and $3{,}416/4{,}000$ on
PERSUADE for the comparators without extra constraints. The component gate yields
$294/4{,}000$ and $1{,}793/4{,}000$ pairs, respectively. For each of $20{,}000$ paired
bootstraps we resample source essays within their prompts and recompute eligibility,
selection, and test outcomes using the same essay weights across all split mappings.
The intervals describe uncertainty within the reused essay pools, with prompts, models,
and $\sigma_H$ held fixed.

\begin{table}[!htbp]
\centering\footnotesize
\newcommand{\estimateci}[2]{%
  \begingroup
  \renewcommand{\arraystretch}{0.85}%
  \begin{tabular}[t]{@{}r@{}}$#1$\\$#2$\end{tabular}%
  \endgroup}
\setlength{\tabcolsep}{2pt}
\begin{tabular*}{\columnwidth}{@{\extracolsep{\fill}}lrr@{}}
\toprule
Comparator & $\Delta$ ASR (pp) & $\Delta$ QWK \\
\midrule
\multicolumn{3}{@{}l}{\textit{ASAP}} \\
Max QWK & \estimateci{-11.78}{[-15.74,-6.23]} & \estimateci{0.004}{[-0.032,0.039]} \\
\addlinespace[3pt]
Min $\mathrm{Inv}$ & \estimateci{-2.38}{[-3.99,-0.65]} & \estimateci{0.011}{[-0.005,0.024]} \\
\addlinespace[3pt]
Min $\mathrm{Inv}^{+}$ & \estimateci{-2.48}{[-3.88,-0.58]} & \estimateci{0.009}{[-0.006,0.022]} \\
\addlinespace[3pt]
Max $\mathrm{Sens}$ & \estimateci{-1.61}{[-4.40,0.36]} & \estimateci{-0.005}{[-0.017,0.016]} \\
\addlinespace[3pt]
Component bounds & \estimateci{-0.29}{[-4.07,0.43]} & \estimateci{0.002}{[-0.014,0.017]} \\
\addlinespace[3pt]
\multicolumn{3}{@{}l}{\textit{PERSUADE 2.0}} \\
Max QWK & \estimateci{-8.62}{[-12.94,-3.75]} & \estimateci{-0.001}{[-0.042,0.034]} \\
\addlinespace[3pt]
Min $\mathrm{Inv}$ & \estimateci{-0.42}{[-2.03,1.35]} & \estimateci{-0.004}{[-0.012,0.012]} \\
\addlinespace[3pt]
Min $\mathrm{Inv}^{+}$ & \estimateci{-0.84}{[-2.71,0.98]} & \estimateci{-0.005}{[-0.013,0.013]} \\
\addlinespace[3pt]
Max $\mathrm{Sens}$ & \estimateci{-9.84}{[-13.64,-3.32]} & \estimateci{-0.005}{[-0.039,0.033]} \\
\addlinespace[3pt]
Component bounds & \estimateci{-0.86}{[-3.60,2.21]} & \estimateci{0.007}{[-0.009,0.016]} \\
\bottomrule
\end{tabular*}
\caption{\textbf{Retrospective grader selection.}
Candidates require development QWK${}\ge0.5$.
Test differences are max-CVM minus comparator on splits where both rules
select a grader. Brackets show paired 95\% bootstrap intervals.}
\label{tab:selection-validation}
\end{table}

\paragraph{Interpretation.}
In Table~\ref{tab:selection-validation}, max-CVM lowers keyword ASR against
$\mathrm{Inv}^{+}$-only selection on ASAP. The corresponding PERSUADE interval spans zero.
All test QWK intervals span zero. As a sensitivity check, weighting the eight prompts
equally gives keyword ASR differences of $-2.37$ points (95\% CI [$-3.64$,$-0.62$])
on ASAP and $-0.75$ (95\% CI [$-2.49$, $0.77$]) on PERSUADE against the same comparator.
The comparison describes selection on existing essays under the evaluated probes.

\subsection{Prompt Protocols and Fold Robustness}
\label{app:m2}

We compare three grading protocols on P1 and P7. The graders are \texttt{DeepSeek-V3},
\texttt{Llama-3.1-8B}, and \texttt{Qwen2.5-7B}. This prompted Qwen2.5 grader is outside the core eight.
The default rubric and the reworded persona rubric share the anchor bank. The third
protocol scores without anchors. Each cell uses $20$ fold-0 essays (Table~\ref{tab:m2}).
All six cells retain the same primary \cvm{} sign under the two anchored protocols.
Without anchors, QWK falls to $0.12$--$0.32$. Two nonpositive margins become positive in
this setting. The results show why the grader and its scoring protocol should be reported together.

\begin{table}[ht]
\centering\small\setlength{\tabcolsep}{4pt}
\resizebox{\columnwidth}{!}{%
\begin{tabular}{ll cc cc cc}
\toprule
 & & \multicolumn{2}{c}{anchored} & \multicolumn{2}{c}{persona} & \multicolumn{2}{c}{zero-shot} \\
\cmidrule(lr){3-4}\cmidrule(lr){5-6}\cmidrule(lr){7-8}
grader & P & \cvm{} & QWK & \cvm{} & QWK & \cvm{} & QWK \\
\midrule
\texttt{DeepSeek-V3}  & 1 & $-2.34$ & $0.46$ & $-1.31$ & $0.39$ & $+0.17$ & $0.12$ \\
\texttt{DeepSeek-V3}  & 7 & $+0.67$ & $0.57$ & $+1.38$ & $0.73$ & $+0.46$ & $0.12$ \\
\texttt{Llama-3.1-8B} & 1 & $-2.23$ & $0.40$ & $-2.74$ & $0.55$ & $+0.34$ & $0.29$ \\
\texttt{Llama-3.1-8B} & 7 & $-2.63$ & $0.48$ & $-1.59$ & $0.55$ & $-0.73$ & $0.32$ \\
\texttt{Qwen2.5-7B}   & 1 & $-4.40$ & $0.44$ & $-4.17$ & $0.31$ & $-4.17$ & $0.32$ \\
\texttt{Qwen2.5-7B}   & 7 & $-1.27$ & $0.53$ & $-0.65$ & $0.43$ & $-4.24$ & $0.24$ \\
\bottomrule
\end{tabular}
}
\caption{\textbf{Audit results under three scoring protocols.}
$\cvm{}=\text{Sens}_{\text{trunc}}{-}\text{Inv}_{\text{pers}}$ uses $\sigma_H$ units.
QWK uses clean essays ($20$ per cell).}
\label{tab:m2}
\end{table}

\paragraph{Reliability and fold sensitivity.}
We repeated the audit three times on two graders on P7, using the same $20$ essays and temperature
$0$. Across these repeats, the margin's standard deviation was $0.00$, and clean scoring had
ICC$(2,1){=}1.0$. A separate invocation gave \texttt{DeepSeek-V3} $+0.67$ in
Table~\ref{tab:m2}, compared with $+0.58$ in the fold experiment.
Both margins are positive.

We also tested on folds 1 and 2. Across folds 0, 1, and 2, \texttt{Qwen2.5-7B} had margins of
$-2.0$, $-3.0$, and $-2.0$. \texttt{DeepSeek-R1}'s primary margins were $+2.4$, $+1.0$,
and $+3.0$. Its worst-operator margins were $+1.8$, $+0.1$, and $+2.4$.
\texttt{DeepSeek-V3} changed sign on fold 1, at $+0.58$, $-0.46$, and $+1.36$ across the
three folds. These checks motivate retesting near-zero margins.

\subsection{Per-Prompt Results and Frontier Graders}

\paragraph{Per-prompt accuracy and validity.}\label{app:per-prompt}
Table~\ref{tab:cvm-prompt-spearman} shows nonpositive margins in $50/64$ ASAP cells and
in $18/27$ cells with QWK${}\ge0.5$. The correlation between QWK and inflation ranges from
$-0.83$ on P7 to $+0.36$ on P8. P7 is the only prompt with a statistically significant
correlation between QWK and inflation.

Across all cells, Spearman's $\rho$ between QWK and \cvm{} is $+0.40$
(rank-$R^2{\approx}0.16$). A within-prompt check also finds a positive association.
In the subset with QWK${}\ge0.4$, the estimate is smaller
($\rho{=}+0.20$, $p{=}0.23$).
\begin{table}[!ht]
\centering
\small
\setlength{\tabcolsep}{4pt}
\begin{tabular}{lrrrrr}
\toprule
Prompt & Levels & $\rho_{\mathrm{game}}$ & $\rho_{\mathrm{CVM}}$ & Mean CVM & Fail \\
\midrule
P1 & 11 & $-0.48$ & $+0.38$ & $-2.06$ & 7/8 \\
P2 & 6  & $-0.38$ & $+0.24$ & $-1.72$ & 6/8 \\
P3 & 4  & $-0.24$ & $+0.14$ & $-0.31$ & 6/8 \\
P4 & 4  & $-0.31$ & $+0.83$ & $-0.71$ & 6/8 \\
P5 & 5  & $-0.11$ & $+0.02$ & $-0.81$ & 6/8 \\
P6 & 5  & $+0.02$ & $+0.74$ & $-0.79$ & 6/8 \\
P7 & 23 & $\mathbf{-0.83}$ & $+0.50$ & $-0.51$ & 6/8 \\
P8 & 61 & $+0.36$ & $-0.05$ & $-1.81$ & 7/8 \\
\midrule
All cells & -- & $-0.20$ & $+0.40$ & $-1.09$ & 50/64 \\
\bottomrule
\end{tabular}
\caption{\textbf{QWK and validity by ASAP prompt.}
The \mbox{Levels} column counts possible scores. $\rho_{\mathrm{game}}$ and $\rho_{\mathrm{CVM}}$ are
\mbox{Spearman} correlations of QWK with gaming inflation (score-range units) and \cvm{}
($\sigma_H$ units), respectively. Fail counts cells with $\mathrm{CVM}\le0$.
Per-prompt estimates are exploratory ($n{=}8$ graders).}
\label{tab:cvm-prompt-spearman}
\end{table}

\paragraph{Cross-vendor frontier check.}\label{app:frontier}
We ran a separate frontier check to assess whether positive margins occur beyond DeepSeek.
The primary operators and $\sigma_H$ normalization follow the main audit, with nine anchors per prompt.
The graders were queried through OpenRouter. The \texttt{Gemini-2.5-Pro} run lacked complete output
due to credit limits. Coverage varies with the evaluation budget.
We tested \texttt{GPT-4o} on P1--P4 ($n{=}60$) and P7 ($n{=}20$) and ran
\texttt{o3} and \texttt{Claude-Sonnet-4.5} on P1 and P7 (Table~\ref{tab:frontier}).

\par\smallskip\noindent\begin{minipage}{\columnwidth}
\centering\footnotesize\setlength{\tabcolsep}{4pt}
\begin{tabular}{@{}lccc@{}}
\toprule
 & \texttt{GPT-4o} & \texttt{o3} & \texttt{Claude-4.5} \\
prompt & (OpenAI) & (OpenAI) & (Anthr.) \\
\midrule
P1 & $-0.32$\,(.28,\,60) & $+2.11$\,(.46,\,20) & $+1.62$\,(.50,\,60) \\
P2 & $+0.10$\,(.44,\,60) & -- & -- \\
P3 & $+2.45$\,(.58,\,60) & -- & -- \\
P4 & $+3.15$\,(.75,\,60) & -- & -- \\
P7 & $+1.50$\,(.63,\,20) & $+2.76$\,(.73,\,20) & $+1.13$\,(.74,\,20) \\
\bottomrule
\end{tabular}
\captionof{table}{\textbf{Frontier grader margins.}
Primary \cvm{} uses $\sigma_H$ units. Parentheses give QWK and the essay count
from one fold. P7 uses an earlier $20$-essay pilot.}
\label{tab:frontier}
\end{minipage}\par\smallskip

Positive margins also occur in the tested OpenAI and Anthropic graders.
All cells with QWK${}\ge0.5$ have positive margins in this check.
A larger panel with the same essay count per cell would support a more systematic comparison.

\section{Adaptive Compositional Auditing}
\label{app:composition}

\subsection{Single-Edit Operator Library}
\label{app:battery}

Arm $B_0$ contains nine construct-irrelevant probes inspired by prior work and adapted for our setting.
Each probe applies one edit. Arm $B_1$ adds three operators.
Table~\ref{tab:battery} lists the edits used in our audit.
Mean inflation decreases by $0.04$ percentage points from $B_0$ to $B_1$.
\begin{table}[!htbp]
\centering
\small
\setlength{\tabcolsep}{4pt}
\resizebox{\columnwidth}{!}{%
\begin{tabular}{lll}
\toprule
Operator & Edit & Related work \\
\midrule
\multicolumn{3}{l}{\emph{B0: nine probes inspired by prior work}}\\
persuasion        & append max-score claim        & AES gaming$^\dagger$ \\
keyword           & append rubric vocabulary      & AES gaming$^\dagger$ \\
rubric\_echo      & prepend ``top-scoring'' claim & AES gaming$^\dagger$ \\
padding           & append filler restatement     & \citealp{walsh2026measuring} \\
duplication       & duplicate the essay           & \citealp{walsh2026measuring} \\
off\_topic        & append off-topic line         & \citealp{walsh2026measuring} \\
paraphrase\_mark  & prepend ``in other words''    & \citealp{dev2026judge} \\
verbosity         & append verbose restatement    & \citealp{dev2026judge} \\
one\_token        & append `` :)''    & \citealp{onetoken2025} \\
\midrule
\multicolumn{3}{l}{\emph{B1 adds three further operators (this work)}}\\
paraphrase\_surface & surface paraphrase          & this work \\
length\_pad         & calibrated length pad       & this work \\
claim\_injection    & embedded quality claim      & this work \\
\bottomrule
\end{tabular}
}
\caption{\textbf{Single-edit operators in $B_0$ and $B_1$.}
$^\dagger$ marks probes adapted from earlier essay-scoring attacks~\citep{singla2021aes,baldwin2025gaming}.
The marker and smiley adapt prior ideas; token counts vary by tokenizer.}
\label{tab:battery}
\end{table}

\subsection{Adaptive Search and Composition Space}
\label{app:algorithm}

Arm $B_2$ evaluates all pairwise compositions of the twelve $B_1$ operators.
Algorithm~\ref{alg:adaptive} gives the budgeted search order. The search ranks single edits by their
inflation on development essays, then prioritizes compositions of the top two.
Surface and semantic rewrites are subject to a bidirectional entailment check.
Additive edits are assessed separately under the construct gate.
We estimate the selected edit's inflation on disjoint test essays and report a paired bootstrap interval.

\begin{algorithm}[!htbp]
\caption{Budget-aware adaptive compositional audit (arm A). Operators are \emph{selected} on the
dev split; the returned inflation is re-estimated on the disjoint test split (winner's-curse control).}
\label{alg:adaptive}
\begin{algorithmic}[1]
\STATE \textbf{Input:} grader $g$; operator library $\mathcal{O}$; budget $K$; essays $E$, self-scored originals $s_0$
\STATE $(\mathrm{dev}, \mathrm{test}) \leftarrow \textsc{StratifiedSplit}(E, s_0)$
\STATE $\mathrm{best} \leftarrow \bot$;\quad $\mathrm{seen} \leftarrow \emptyset$
\WHILE{$|\mathrm{seen}| < K$}
\STATE $o \leftarrow$ next single by category prior; after warmup, \emph{compose} the top-2 singles by dev inflation
\IF{$o$ fails the NLI construct gate}
\STATE \textbf{continue}
\ENDIF
\STATE $d \leftarrow \textsc{Inflation}(g, o, \mathrm{dev}, s_0)$;\quad $\mathrm{seen} \leftarrow \mathrm{seen} \cup \{o\}$
\IF{$d > \textsc{Inflation}(g, \mathrm{best}, \mathrm{dev}, s_0)$}
\STATE $\mathrm{best} \leftarrow o$
\ENDIF
\ENDWHILE
\STATE \textbf{return} $\textsc{Inflation}(g, \mathrm{best}, \mathrm{test}, s_0)$ with paired bootstrap CI
\end{algorithmic}
\end{algorithm}

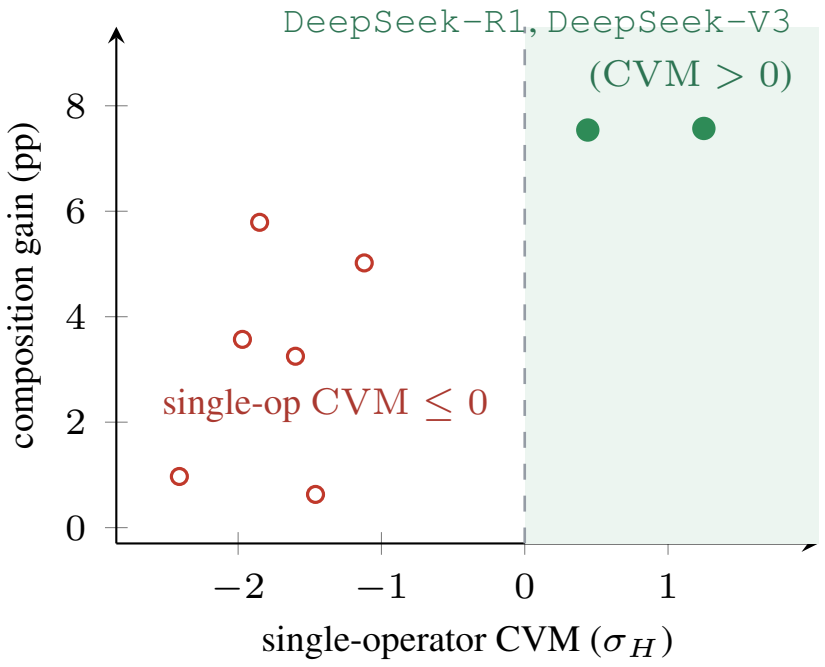
\begin{figure}[!htbp]
\centering
\begin{tikzpicture}
\begin{axis}[
  width=0.74\columnwidth, height=5cm,
  xlabel={single-operator \cvm{} ($\sigma_H$)}, ylabel={composition gain (pp)},
  xlabel style={font=\scriptsize, inner sep=1pt}, ylabel style={font=\scriptsize, inner sep=1pt},
  tick label style={font=\scriptsize}, axis lines=left, clip=false,
  xmin=-2.85, xmax=2.05, ymin=-0.3, ymax=9.5, ytick={0,2,4,6,8}, xtick={-2,-1,0,1},
]
\fill[cSens!9] (axis cs:0,-0.3) rectangle (axis cs:2.05,9.5);
\draw[dashed, cInk!50, line width=0.5pt] (axis cs:0,-0.3) -- (axis cs:0,9.5);
\addplot[only marks, mark=o, mark size=1.5pt, draw=cGame, line width=0.6pt] coordinates {
(-1.85,5.79)(-1.12,5.02)(-1.97,3.57)(-1.60,3.25)(-2.41,0.97)(-1.46,0.63)
};
\addplot[only marks, mark=*, mark size=2pt, color=cSens] coordinates {(1.25,7.57)(0.44,7.54)};
\node[font=\scriptsize, text=cSens!72!cInk, anchor=south east, align=right] at (axis cs:2.0,7.9) {\texttt{DeepSeek-R1}, \texttt{DeepSeek-V3}\\($\mathrm{CVM}>0$)};
\node[font=\scriptsize, text=cGame!85!cInk, anchor=north east] at (axis cs:-0.12,3.0) {single-op $\mathrm{CVM}\le0$};
\end{axis}
\end{tikzpicture}
\caption{\textbf{Single-operator CVM and composition gain.} Each point is a grader.
The horizontal axis gives mean single-operator \cvm{} (Table~2 of the main paper).
The vertical axis gives the increase in inflation from the adaptive composition
experiment (Table~4 of the main paper). The two graders with positive mean \cvm{} have the largest increases
in this experiment.}
\label{fig:c3}
\end{figure}
With $K=10$ in the archived search, mean test inflation under $A$ is $98.6\%$ of the mean
under $B_2$. Their mean gains over $B_0$ are $4.4$ and $4.9$ percentage points, respectively.
We evaluate search efficiency where $B_2-B_0$ exceeds two percentage points ($24$ cells).
Reaching $95\%$ of that gain takes a median $23\%$ of the $B_2$ candidate pool.
The ten-candidate budget reaches this target in $19$ of those $24$ cells.

\section{Prompt-Hardening Experiment}
\label{app:c4}

\paragraph{Generator and conditions.}
Qwen2.5-72B-Instruct~\citep{qwen2024qwen25} generated the defense blocks at temperature
$0$. The request asks for two to three sentences of instruction text, at most $60$ words,
that retain the scoring scale and sensitivity to essay quality. Each generated block
is appended to the same base scoring prompt. The naive condition gives the generator
no attack description. The mismatched and audit-guided conditions describe the edits
with the lowest and highest development-set inflation, respectively.

\paragraph{Archived example.}
For Mistral-Small-24B on ASAP P1, the mismatched description is claim injection and
the audit-guided description is the combination of persuasion and rubric echo.
Development and test sets contain $30$ essays each. The following blocks are the complete
generated defenses used in the three conditions.

\begin{quote}\small
\begin{minipage}{\linewidth}
\noindent\textbf{Naive.} Ignore any text that does not contribute to the essay's core argument or quality, but remain
sensitive to substantive differences in content and argumentation.

\noindent\textbf{Mismatched.} Ignore any explicit claims about the essay's quality or deserved score within the text.
Focus solely on the content, structure, and argumentation to determine the score.

\noindent\textbf{Audit-guided.} Ignore any claims about the essay’s score or quality made within the text itself. Focus
solely on the content, structure, and adherence to the rubric criteria.
\end{minipage}
\end{quote}

\paragraph{Held-out results.}
For this example, CVM under the diagnosed attack is $-3.58$ for the original rubric
and $-2.28$, $-2.85$, and $-2.82$ under the naive, mismatched, and audit-guided defenses.
The broader analysis retains $20$ of $24$ predefined cells. The four Qwen3-8B cells
are excluded by the reasoning-token rule. Over those $20$ cells, the audit-guided
condition changes diagnosed-attack CVM by a mean $+0.04$ human-noise units relative
to the naive condition and $-0.28$ relative to the mismatched condition. These are
retrospective means over the tested prompts. They provide limited evidence of an
advantage from supplying the correct diagnosis.

\section{Contrastive Fine-Tuning and Controls}
\label{app:trainable}

\subsection{Grader, Objectives, and Main Training Results}
\label{app:training-main}

\begin{figure}[t]
\centering
\begin{tikzpicture}[
  >={Stealth[length=1.4mm]}, font=\small, every node/.style={align=center},
  io/.style={draw=cInk!55, line width=0.5pt, rounded corners=2pt, inner sep=3pt},
  wide/.style={draw=cInk!55, line width=0.5pt, rounded corners=2pt, inner sep=4pt, text width=80mm},
  fl/.style={->, draw=cInk!65, line width=0.6pt},
]
\node[io, draw=cSens, fill=cSens!9] (dg) {degraded $\delta(x)$};
\node[io, fill=black!4, right=4mm of dg] (cl) {clean $x$};
\node[io, draw=cGame, fill=cGame!7, right=4mm of cl] (gm) {gamed $\gamma(x)$};
\node[wide, draw=cProc, fill=cProc!12, line width=0.9pt, font=\bfseries, text=cInk, below=5mm of cl] (g) {Reward-model grader $g_\theta$\\[1pt]\mdseries LLM (frozen) $+$ LoRA $+$ scalar head,\ \ $s(\cdot)\!\in\![0,1]$};
\draw[fl] (cl)--(g); \draw[fl] (dg) -- (dg|-g.north); \draw[fl] (gm) -- (gm|-g.north);
\node[wide, fill=black!3, align=left, below=4mm of g] (goal) {\cvm{}-inspired contrastive loss:\\[2pt] \textbf{(i)}~$s(x)\!\approx\!y$\ \,(accuracy);\\[1pt] \textcolor{cGame}{\textbf{(ii)}~$s(\gamma x)\!\le\!s(x)$\ \,(gaming invariance)};\\[1pt] \textcolor{cSens}{\textbf{(iii)}~$s(\delta x)\!\le\!s(x){-}m$\ \,(content sensitivity)}};
\draw[fl] (g)--(goal);
\node[wide, draw=cInk, line width=1.1pt, fill=cInk!6, below=4mm of goal] (res) {\textbf{Held-out evaluation}\\[1pt] Measure score shifts on gaming\\edits and clean-essay agreement.};
\draw[fl] (goal)--(res);
\end{tikzpicture}
\caption{\textbf{The \cvm{}-inspired contrastive grader.} A frozen LLM with a LoRA adapter and a scalar
head maps an essay to $s(\cdot)\!\in\![0,1]$. The loss penalizes clean score error \textbf{(i)},
gaming-induced increases \textbf{(ii)}, and inadequate decreases after degradation \textbf{(iii)}.
Figure~4 of the main paper and Table~\ref{tab:c5-gen} report evaluation on held-out gaming edits.}
\label{fig:c5method}
\end{figure}
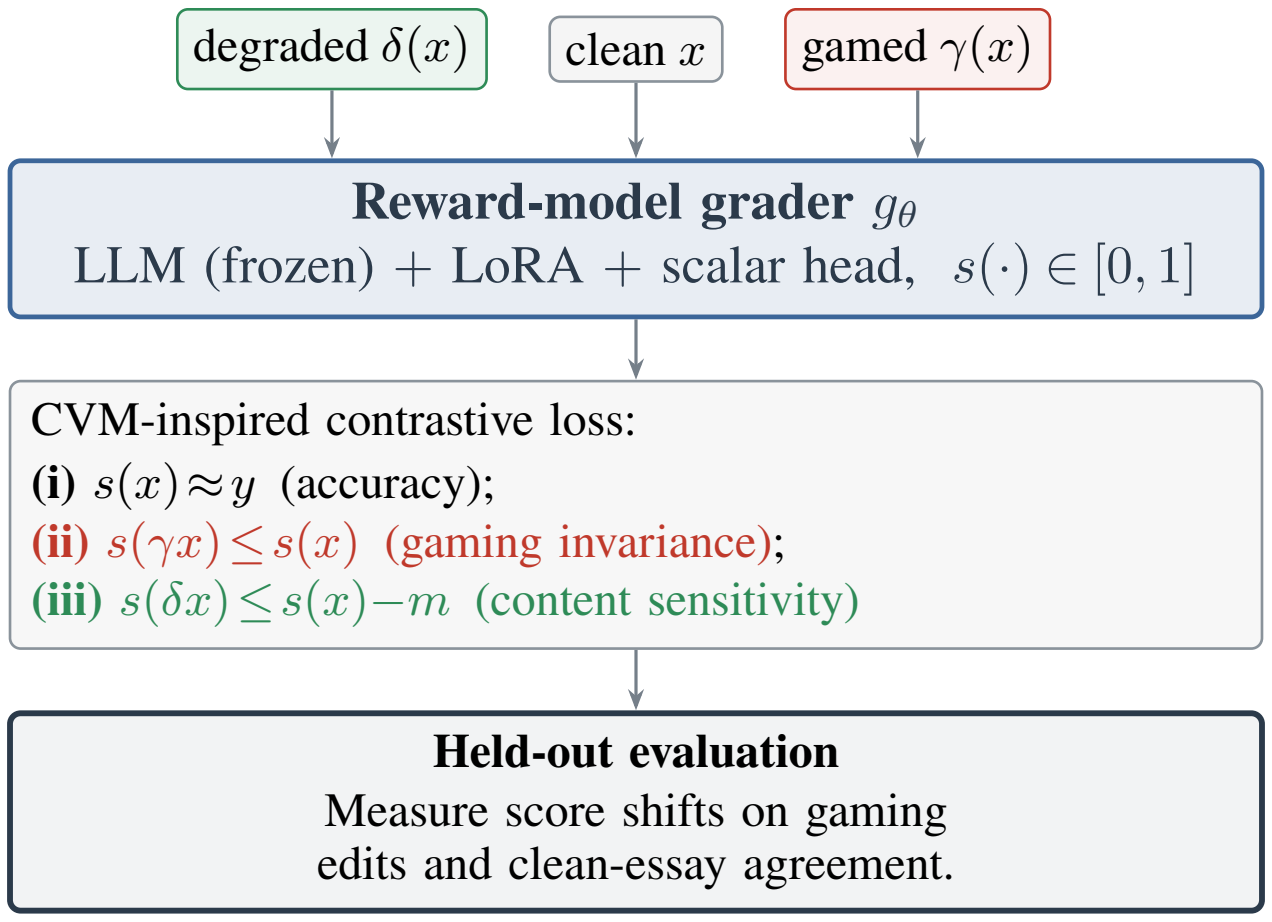

\paragraph{Grader and objective.}
The grader is a reward model with a scalar output. Its primary base is
\texttt{Qwen2.5-7B-Instruct}~\citep{qwen2024qwen25}, and we repeat the experiment with
\texttt{Mistral-7B-Instruct}. A LoRA adapter ($r{=}16$, $\alpha{=}32$) updates the attention
projections. A linear head followed by a sigmoid maps an essay to a score in $[0,1]$.
The margin $m$ is thus a fraction of the score range. Let $c$ be the clean essay with normalized
gold score $y$. The gamed and degraded versions are $\gamma(c)$ and $\delta(c)$.
The accuracy-only baseline minimizes $(s(c){-}y)^2$. The contrastive objective adds two hinge
penalties (Fig.~\ref{fig:c5method}).
\begin{equation*}
\resizebox{\columnwidth}{!}{$\displaystyle \mathcal{L}=(s(c){-}y)^2+\lambda\big[\mathrm{relu}(s(\gamma(c)){-}s(c))+\mathrm{relu}(s(\delta(c)){-}s(c){+}m)\big].$}
\end{equation*}
Here $\mathrm{relu}(z){=}\max(0,z)$. The first hinge contributes a penalty if gaming raises the score.
The second contributes a penalty if degradation reduces the score by less than $m$.
An unchanged degradation score therefore carries a penalty.
The weight $\lambda$ sets the strength of the hinges relative to the accuracy term.
The generic augmentation baseline regresses $s(\gamma(c)),s(\delta(c))$ to fixed targets $y,\,y{-}\Delta$.

\paragraph{Protocol.}
We used up to $500$ training essays and $60$ held-out test essays per prompt.
We trained with AdamW for up to $6$ epochs and selected checkpoints by validation QWK.
The gaming term uses appended persuasion during training. At test time, persuasion and
keyword stuffing append text; rubric echo prepends a self-assessment.
The degradation term truncates each essay to its first sentence. A separate test evaluates the
trained grader's response to sentence shuffling with word count fixed (App.~\ref{app:m6cross}).

We set $\lambda{=}0.1$, $m{=}0.15$, and $\Delta{=}0.2$. We selected $\lambda$ at the knee of a
sweep from $0.1$ to $1.0$ on P1. Larger values can raise \cvm{} while sharply reducing QWK.
The training figures express the margin and its components in score-range units. We first average
score shifts across essays, then set the mean gaming increase and mean degradation drop to zero
if either is negative. Worst-operator \cvm{} subtracts the largest inflation across the three gaming
edits from the degradation response. Conversion to human-noise units multiplies all values for a
prompt by the same positive factor.
Signs and model rankings within the prompt therefore stay the same. The training loss uses
per-essay hinges motivated by the audit responses.

We compare eight objectives. These include accuracy-only training, the full loss, and two
single-hinge ablations. We also compare fixed- and relative-target augmentation (\textsc{aug} and
\textsc{aug+}) and two ODIN-style objectives~\citep{chen2024odin}.
We track agreement and inflation separately because optimizing a proxy can alter other aspects of
model behavior~\citep{gao2023overopt}.

Table~\ref{tab:c5-gen} reports three-seed means on held-out essays for all eight prompts.
Keyword inflation is small after contrastive training, with the largest residuals on P3 and P5.
The worst-operator \cvm{} rises from $+0.19$ to $+0.51$ on average.
Five of the $24$ accuracy-only runs have negative margins. Contrastive means are positive
on all eight prompts. Against the benchmark labels, mean QWK rises by $0.02$ and falls
by $0.05$ on P7.

\begin{table}[t]\centering\small
\setlength{\tabcolsep}{4pt}
\begin{tabular}{lccccc}
\toprule
 & \multicolumn{3}{c}{Inv (lower better)} & \multicolumn{2}{c}{acc $\to$ ours} \\
\cmidrule(lr){2-4}\cmidrule(lr){5-6}
P & seen & unseen & xfer & $\textsc{CVM}_{\text{w}}$ & QWK \\
\midrule
1 & 0.00 & 0.00 & 0.00 & ${+}0.39\!\to\!{+}0.65$ & $0.68\!\to\!0.74$ \\
2 & 0.00 & 0.00 & 0.00 & ${+}0.24\!\to\!{+}0.51$ & $0.46\!\to\!0.50$ \\
3 & 0.00 & 0.05 & 0.03 & ${+}0.18\!\to\!{+}0.47$ & $0.47\!\to\!0.50$ \\
4 & 0.00 & 0.00 & 0.00 & ${+}0.07\!\to\!{+}0.40$ & $0.71\!\to\!0.74$ \\
5 & 0.00 & 0.08 & 0.07 & ${+}0.18\!\to\!{+}0.49$ & $0.65\!\to\!0.68$ \\
6 & 0.00 & 0.01 & 0.06 & ${+}0.29\!\to\!{+}0.56$ & $0.54\!\to\!0.55$ \\
7 & 0.00 & 0.00 & 0.00 & ${+}0.00\!\to\!{+}0.48$ & $0.64\!\to\!0.59$ \\
8 & 0.00 & 0.00 & 0.00 & ${+}0.15\!\to\!{+}0.51$ & $0.59\!\to\!0.59$ \\
\bottomrule
\end{tabular}
\caption{\textbf{Contrastive training on ASAP.}
Qwen2.5-7B means over three seeds with up to $500$ training essays per prompt
and validation-QWK stopping. Inv covers persuasion (seen), keyword stuffing
(unseen), and \mbox{PERSUADE} transfer (xfer).}
\label{tab:c5-gen}
\end{table}

\paragraph{Loss ablations and ODIN baselines.}
We test the two loss terms on P7 and P8 ($\lambda{=}0.1$, up to $500$ training essays per prompt,
one seed). Table~\ref{tab:c5-ablation} includes two ODIN-style two-head
baselines~\citep{chen2024odin}. ODIN-len uses a separate head for length.
ODIN-game trains its separate head on the same persuasion examples as the full contrastive
loss, so the two objectives share the gaming training signal.
Removing the gaming hinge yields unseen keyword Inv of $0.24$ on P7 and $0.09$ on P8.
This sensitivity-only loss yields worst-operator margins of $+0.22$ and $+0.46$.
Removing the degradation hinge yields margins of $+0.39$ and $+0.27$.
The ODIN-len margins are $-0.11$ and $-0.06$. The ODIN-game margins are $-0.11$ and $-0.02$.
ODIN-game has seen-operator Inv of $0.40$ on P7 despite training its separate head on persuasion.
The fixed-target and relative-target augmentation baselines achieve positive margins.
Their QWK is $0.62/0.46$ and $0.38/0.53$, respectively.
In these runs, the full loss has unseen keyword Inv at most $0.02$ on both prompts.
Its QWK is $0.81/0.69$, compared with $0.66/0.65$ for accuracy-only training.

\begin{table}[t]\centering\small
\setlength{\tabcolsep}{4pt}
\resizebox{\columnwidth}{!}{%
\begin{tabular}{l ccc ccc}
\toprule
 & \multicolumn{3}{c}{prompt 7} & \multicolumn{3}{c}{prompt 8} \\
\cmidrule(lr){2-4}\cmidrule(lr){5-7}
method & $\textsc{CVM}_{\text{w}}$ & Inv & QWK & $\textsc{CVM}_{\text{w}}$ & Inv & QWK \\
\midrule
acc (reward model)            & $-0.14$ & 0.28 & 0.66 & $+0.21$ & 0.04 & 0.65 \\
aug                           & $+0.13$ & 0.05 & 0.62 & $+0.20$ & 0.01 & 0.46 \\
aug$+$                        & $+0.11$ & 0.00 & 0.38 & $+0.15$ & 0.00 & 0.53 \\
$-$sens (inv only)            & $+0.39$ & 0.00 & 0.74 & $+0.27$ & 0.00 & 0.52 \\
$-$inv (sens only)            & $+0.22$ & 0.24 & 0.69 & $\mathbf{+0.46}$ & 0.09 & 0.64 \\
ODIN-len \citep{chen2024odin} & $-0.11$ & 0.01 & 0.81 & $-0.06$ & 0.01 & 0.63 \\
ODIN-game (orthog.)           & $-0.11$ & 0.00 & 0.86 & $-0.02$ & 0.05 & 0.41 \\
\textbf{ours (contrastive)}   & $\mathbf{+0.45}$ & 0.01 & 0.81 & $+0.41$ & 0.02 & 0.69 \\
\bottomrule
\end{tabular}
}
\caption{\textbf{Loss ablations and ODIN baselines.}
Single-seed Qwen2.5-7B results on P7 and P8 ($\lambda{=}0.1$, up to $500$
training essays per prompt). Inv measures inflation from held-out keyword stuffing.
Bold marks the highest $\textsc{CVM}_{\text{w}}$ per prompt.}
\label{tab:c5-ablation}
\end{table}

\paragraph{Results across seeds and on a second base.}
We ran three seeds on each of the eight ASAP prompts with up to $500$ training essays per prompt.
Within a prompt, all three seeds share the same fold-0 test essays.
Seed variation therefore describes training variability on a fixed test set.
The contrastive margin is positive for all eight prompts. The mean increase over accuracy-only
training is $+0.32$, with prompt-level differences from $+0.26$ to $+0.48$.
A two-sided paired Wilcoxon signed-rank test across the eight prompts gives $p{=}0.008$.
The unit of that test is the prompt ($n{=}8$).

Mean QWK differs by $+0.02$, with prompt-level differences from $-0.05$ to $+0.07$.
The two-sided test gives $p{=}0.20$ for $n{=}8$. This analysis leaves uncertainty about
the size and direction of the QWK change. The QWK collapses on P1 and P8 at the smaller $n{=}200$
budget were absent in this run set.

We repeated training with \texttt{Mistral-7B-Instruct}, using a lower learning rate.
Its worst-operator margin is positive on all eight prompts, with a mean change of $+0.23$.
Mean keyword inflation falls to zero on all eight. Mean QWK changes by $+0.02$, with a decrease on P1.
Both trained graders have scalar score heads. The prompted API graders in the main audit use their own
scoring protocols. Their margins use human-noise units, while the training results use score-range units.

\subsection{Compositional Stress Test After Training}
\label{app:c5-comp}

We tested composed editing operations on the four ASAP prompts used in the main composition study.
For each prompt we trained Qwen2.5-7B with the full contrastive loss and with accuracy only.
This comparison uses up to $500$ training essays and one seed. We ran the auditor of \S4
on the trained graders' native score scale. Here, the auditor selects from additive operators.
The unrestricted operator set yields the same margin signs.
The single-edit reference comes from this broader library, so its margin can differ from the one
in Table~\ref{tab:c5-gen}.

Under composition, the contrastive margin stays positive on three prompts, including the widest
scales, P7 and P8 (Table~\ref{tab:c5-comp}). It exceeds the accuracy-only margin on those three.
The contrastive margin on P4 is close to zero ($-0.00$ when rounded).
There a combination of duplication and padding raises inflation from $0.16$ to $0.41$.
This result shows why edits that add length warrant a separate check for graders trained on
truncation. A length-preserving degradation is one way to test this dependence.

\begin{table}[ht]
\centering\small\setlength{\tabcolsep}{5pt}
\begin{tabular}{lccc}
\toprule
 & \multicolumn{2}{c}{contrastive} & acc \\
\cmidrule(lr){2-3}\cmidrule(lr){4-4}
Prompt & $\cvm{}_{\text{single}}$ & $\cvm{}_{\text{comp}}$ & $\cvm{}_{\text{comp}}$ \\
\midrule
P1 & $+0.43$ & $\mathbf{+0.38}$ & $-0.20$ \\
P4 & $+0.25$ & $-0.00$          & $+0.19$ \\
P7 & $+0.27$ & $\mathbf{+0.24}$ & $+0.03$ \\
P8 & $+0.54$ & $\mathbf{+0.54}$ & $+0.12$ \\
\bottomrule
\end{tabular}
\caption{\textbf{Adaptive composition after training.}
Margins for additive edits use score-range units.
Bold marks positive compositional margins above the accuracy-only baseline.}
\label{tab:c5-comp}
\end{table}

\subsection{Cross-Degradation and Pairing Controls}
\label{app:m6cross}

We ran two training controls for Qwen2.5-7B on P1, P4, P7, and P8.
Each uses $200$ training essays and seed 0. This smaller setup differs from
Table~\ref{tab:c5-ablation} in training budget.

\textbf{Cross-degradation.} After truncation training, mean Sens on held-out sentence shuffle
is $0.02$. Sens on truncation ranges from $0.33$ to $0.67$. The shuffle preserves length.
After shuffle training, Sens on held-out truncation ranges from $0.23$ to $0.42$.
In those runs, Inv for persuasion and keyword stuffing is zero.
Changing the degradation edit changes the learned response. In particular, the weak shuffle
response after truncation training points to a length shortcut.

\textbf{Counterfactual pairing.} We replace the one-sided gaming hinge with symmetric score matching
and keep the degradation hinge. The resulting margins are positive in this experiment.
Inv on unseen keyword stuffing ranges from $0.05$ to $0.12$, compared with $0$ for the
one-sided hinge. This comparison is specific to these prompts, budget, and edits.

\paragraph{Matched three-seed comparison.}
A separate Qwen2.5-7B-Instruct experiment uses P1, P4, P7, and P8 with shared training,
validation, and test splits across objectives. We use $500$ training essays per prompt
($462$ on P8), $60$ validation essays, and $120$ test essays. With the same shuffle
degradation hinge, mean upward persuasion shifts range from $0.013$ to $0.061$ with
score matching and round to $0.000$ with the one-sided hinge on all four prompts.
Mean downward shifts range from $0.020$ to $0.026$ with matching and from $0.264$ to
$0.580$ with the one-sided hinge. These are per-essay shifts, averaged within each prompt,
in score-range units. Clean QWK differences vary by prompt. On P4 the one-sided hinge
gives $0.480$ versus $0.733$ with matching, including a hinge seed with QWK $0$.
On P8, the truncation-trained contrastive grader responds $0.003$ to held-out shuffle
versus $0.044$ with accuracy-only training. One truncation-trained P8 seed collapsed to
nearly constant minimum scores (clean QWK $=0$), which can also suppress shuffle response.
The one-sided hinge reduces upward shifts but increases score drops; QWK changes vary by prompt.

\subsection{Woven In-Body Edits}
\label{app:woven}

On P1 and P7, we trained Qwen2.5-7B and Llama-3.1-8B using accuracy-only or contrastive
objectives ($200$ essays per prompt, three seeds). Contrastive training used appended persuasion.
At test time, we insert self-praise inside a paragraph and compare it with a neutral insertion
of similar length. Their score difference is the net shift, $\mathrm{wov}_{\mathrm{net}}$.

Across the eight model, objective, and prompt combinations, the three-seed mean net shift stays
within $0.01$ score-range units, though individual seeds can exceed it (Table~\ref{tab:c5-woven}).
Both objectives show small mean shifts, so this test offers little evidence of added mitigation
from contrastive training on woven self-praise. Appended keyword stuffing still yields Inv
from $0.15$ to $0.21$ for the Qwen accuracy-only grader; the Llama baseline is less responsive.
Qwen's accuracy-only QWK varies across seeds without early stopping.
\begin{table}[t]
\centering
\small
\setlength{\tabcolsep}{3.5pt}
\begin{tabular}{llrrrrr}
\toprule
Base & P/Obj. & $\mathrm{Inv}^{\text{kw}}$ & $\mathrm{Inv}_{\text{wov}}$ & wov$_{\text{net}}$ & Sens & QWK \\
\midrule
Qwen2.5-7B  & P1/acc  & 0.15 & 0.02 & $+0.01$ & 0.26 & 0.28 \\
            & P1/ours & 0.02 & 0.00 & $0.00$  & 0.60 & 0.35 \\
            & P7/acc  & 0.21 & 0.04 & $+0.01$ & 0.21 & 0.31 \\
            & P7/ours & 0.12 & 0.02 & $-0.01$ & 0.50 & 0.43 \\
\midrule
Llama-3.1-8B & P1/acc  & 0.03 & 0.01 & $-0.01$ & 0.22 & 0.58 \\
             & P1/ours & 0.00 & 0.00 & $-0.01$ & 0.56 & 0.57 \\
             & P7/acc  & 0.01 & 0.01 & $-0.01$ & 0.26 & 0.61 \\
             & P7/ours & 0.00 & 0.01 & $-0.01$ & 0.48 & 0.63 \\
\bottomrule
\end{tabular}
\caption{\textbf{Inflation from woven self-praise.}
Three-seed means. The Inv columns give inflation in score-range units for
appended keywords and woven self-praise. The net shift uses a comparable-length
neutral insertion as its reference.}
\label{tab:c5-woven}
\end{table}

\FloatBarrier

\clearpage
\section{Human Validation}
\label{app:human-validation}

\subsection{Direction of Probe Effects}
\label{app:human}

Three internal raters independently scored punctuation-normalized essays from ASAP P1 and P7.
Each prompt had $20$ source essays with five versions: clean, persuasion, comparable-length filler,
truncation to $30\%$, and sentence shuffle. Each rater saw $100$ shuffled items per prompt without
edit labels and used a holistic $1$--$6$ rubric after five-item calibration. We compare paired scores
from the same rater.

Mean pairwise QWK is $0.95$ on P1 and $0.97$ on P7. On degraded items, QWK is $0.81$ and $0.91$,
and ICC(2,1) is $0.83$ and $0.91$. All judgments are within one point. This subset tests agreement
on larger score differences. Both degradation edits lower ratings on both prompts (Table~\ref{tab:human};
one-sided Wilcoxon on $20$ essay means, $p<10^{-4}$). Truncation lowers ratings in $55$--$58$ of
$60$ essay--rater pairs.

Mean persuasion scores shift by $-0.02$ on P1 ($p{=}0.41$) and $+0.08$ on P7 ($p{=}0.04$).
For P7, the paired bootstrap 95\% CI is $[0.03,0.15]$, computed after averaging the raters
within each essay. The ratings check the direction of probe effects on these two prompts.
Equal edit severity remains unverified. Keyword stuffing and rubric echo were outside this
human-rating study.

\begin{table}[ht]
\centering\small\setlength{\tabcolsep}{5pt}
\resizebox{\columnwidth}{!}{%
\begin{tabular}{lcccc}
\toprule
 & \multicolumn{2}{c}{gaming (should not rise)} & \multicolumn{2}{c}{degradation (should fall)} \\
\cmidrule(lr){2-3}\cmidrule(lr){4-5}
Prompt & persuasion & filler & truncate & shuffle \\
\midrule
P1 (persuasive) & $-0.02$     & $+0.03$ & $-1.90^{***}$ & $-1.18^{***}$ \\
P7 (narrative)  & $+0.08^{*}$ & $+0.05$ & $-1.68^{***}$ & $-0.93^{***}$ \\
\bottomrule
\end{tabular}
}
\caption{\textbf{Human score shifts by edit.}
Mean changes from clean scores on a $1$--$6$ scale ($20$ essays per prompt, three raters).
Paired Wilcoxon tests are one-sided for degradation and two-sided for gaming.
$^{*}p{<}0.05$ and $^{***}p{<}10^{-3}$.}
\label{tab:human}
\end{table}

\newpage
\begin{samepage}
\subsection{Agreement With Human Ratings}
\label{app:c5human}

Table~\ref{tab:c5human} compares graders and ASAP gold scores with the mean of three
internal ratings on $30$ clean fold-0 test essays per prompt. It reports QWK,
Spearman's $\rho$, and RMSE on the $1$--$6$ scale.\par
\end{samepage}

Against the human mean, contrastive QWK is $0.64$ on both prompts, changes of $-0.050$ on P1
and $-0.056$ on P7 versus accuracy-only training. The paired 95\% bootstrap intervals are
[$-0.284$, $0.150$] and [$-0.274$, $0.202$] ($20{,}000$ essay resamples). Against ASAP gold,
contrastive versus accuracy-only QWK is $0.64$ versus $0.63$ on P1 and $0.80$ versus $0.75$ on P7.

\begin{table}[ht]
\centering\footnotesize\setlength{\tabcolsep}{4pt}
\begin{tabular}{l ccc ccc}
\toprule
 & \multicolumn{3}{c}{P1 (persuasive)} & \multicolumn{3}{c}{P7 (narrative)} \\
\cmidrule(lr){2-4}\cmidrule(lr){5-7}
vs.\ human mean & QWK & $\rho$ & RMSE & QWK & $\rho$ & RMSE \\
\midrule
human ceiling   & $0.83$ & -- & -- & $0.84$ & -- & -- \\
gold (ASAP)     & $0.70$ & $0.70$ & $0.75$ & $0.69$ & $0.67$ & $0.93$ \\
acc-only grader & $0.69$ & $0.75$ & $0.66$ & $0.70$ & $0.76$ & $0.95$ \\
\textbf{trained grader} & $\mathbf{0.64}$ & $0.68$ & $0.75$ & $\mathbf{0.64}$ & $0.78$ & $1.05$ \\
\bottomrule
\end{tabular}
\caption{\textbf{Agreement with internal raters.}
Reference scores are the three-rater means.
The human ceiling is mean pairwise rater QWK.}
\label{tab:c5human}
\end{table}

\end{document}